\documentclass[suppldata]{interact}
\usepackage[T1]{fontenc}
\usepackage[utf8]{inputenc}
\usepackage{lmodern}
\usepackage{graphicx,array}
\usepackage{xurl}
\usepackage[hidelinks,pdfauthor={},pdftitle={}]{hyperref}
\makeatletter\renewcommand\@seccntformat[1]{\csname the#1\endcsname.\ }\makeatother
\providecommand{\name}[1]{#1}
\begin{document}
\title{The cost of repeated robot reconfiguration: an experimental comparison of imitation learning and conventional programming}
\author{\name{Joung Min Choi, In Seon Jang, Hyun Jong Na, Jin Young Suh, and Si Chan Yang\thanks{CONTACT Hyun Jong Na, Assistant Professor, Hanyang University Business School, Seoul, Republic of Korea. Email: \mbox{henryhjna@hanyang.ac.kr}. The authors are listed in alphabetical order.}}
\affil{Hanyang University Business School, Seoul, Republic of Korea}}
\maketitle

\begin{abstract}
The cost of reprogramming robots limits automation in small-batch production. Imitation learning (IL) has been proposed to reduce this cost by letting operators demonstrate new tasks instead of programming them. However, a short demonstration need not mean a short changeover, and manufacturers have little evidence on how much operator time IL saves over adapting an existing program, or how IL affects cell availability. In this paper, we directly compare IL with conventional programming (CP) on operator time, changeover time, and cost, over two sequences of 27 jobs. Our findings show that IL requires 63\% less operator time but 38\% more changeover time than CP, because the cell waits during training. Whether the labour saving becomes a cost saving depends on what operators do during training and on the period over which costs are assessed. Counting only labour and computing, IL would cost 48\% and 69\% less if operators did other work throughout training, but costs more when operators are idle, as in our experiment. Even then, IL costs 30\% less over the last 18 jobs of one sequence, but 7\% more over all 27. We derive break-even conditions against which manufacturers can compare their programming times, staffing, and cell value.
\end{abstract}


\section{Introduction}

In long production runs, a manufacturer can spread the cost of programming a robot over many units. However, in small batches, frequent changes in parts and layouts make programming costly even when the robot performs the operation quickly (Antonelli, Astanin, and Bruno 2016; Löfving et al. 2018). Imitation learning (IL) offers a way to reduce this burden (Barekatain, Habibi, and Voos 2024; Ravichandar et al. 2020). Instead of writing a program, an operator demonstrates the task, and a policy such as Action Chunking with Transformers (ACT) learns the task from a small number of demonstrations (Zhao et al. 2023). Robot suppliers now offer such systems for industrial use, and the industry press presents them as a way to reduce both reprogramming effort and downtime when products change (Riley 2026).

However, less effort does not necessarily mean less downtime. For example, in a trial at a plant of an automotive supplier in Spain, an engineer demonstrated a packing task to a humanoid robot twelve times in 11 minutes, but the first packing trial began only 90 minutes after the first demonstration (Mouret 2026; Novares 2026). The time an operator spends on demonstration therefore tells a manufacturer little about how long the cell will be down. A plant can reassign an operator while a policy trains, but it cannot run the cell until the policy has been tested. IL thus separates the operator's time from the cell's time during a changeover, and the value of IL to a plant depends on how the plant uses each of them. Plants deciding whether to adopt the technology currently have little measured evidence on which to base that decision. In a 2026 survey of 425 large companies in Germany that use or are exploring physical AI, about half of those without a system in productive use assessed its expected benefits mainly from managers' judgement or rough estimates (KPMG 2026).

Research on robot learning and on robot programming provides complementary evidence for this decision. Studies of robot learning document the time needed to collect demonstrations and train a policy (Chen et al. 2026; Hausdörfer et al. 2026; Muppidi et al. 2026). Studies of programming interfaces measure how long operators spend teaching a robot (Stenmark, Haage, and Topp 2017; Villagrossi et al. 2023), and work on reconfigurable production systems estimates the time and cost of adapting existing control programs (Mabkhot et al. 2026). Some studies compare learned policies directly with engineered solutions such as conventional programming (CP), but they report how well each performs a task, not how much time or cost each requires (Hausdörfer et al. 2026; Herzog et al. 2023). Hence, manufacturers still do not know when IL reduces the cost of repeated reconfiguration. Answering this question requires two comparisons. First, the operator time and cell downtime of IL and CP must be compared on the same jobs. Second, both methods must be followed over successive jobs, because both can reuse earlier work and the difference between them may change as jobs accumulate.

Therefore, in this paper, we conduct an experiment that makes both comparisons. We apply CP and IL to the same 27 jobs on a single cell. Each job combines one of three parts with one of three pick positions and one of three place positions, and we run the jobs in two sequences. In one sequence the place position changes on every job, and in the other the part changes on every job. Under CP, operators reuse earlier waypoints, and under IL, they fine-tune the preceding policy. Each job ends when the robot has completed three consecutive successful trials. The design thus provides 54 matched comparisons of two quantities, namely the time operators spend on a reconfiguration and the changeover time, measured until the cell meets the same acceptance criterion.

We find that IL saves labour but delays production. Specifically, IL reduces operator time by 63\% on average, and the saving consistently appears in 53 of the 54 comparisons. In 27 of those cases, however, the cell is not ready any sooner, because training takes at least as long as the operator time saved, and mean changeover time rises by 38\%. As a result, a plant that tracks only changeover time would overlook a labour saving in half of the comparisons. Moreover, the delay arises mainly in the early jobs. In the sequence with frequent part changes, IL finishes sooner on two thirds of the jobs and yet takes longer in total, because a few long training runs near the start outweigh the gains on later jobs.

More importantly, whether the labour saving is worth the delay depends on two factors: how operators spend the training time and the horizon over which costs are assessed. On the first, the same technology can be the cheaper or the more expensive choice, depending on how a plant assigns its operators. Counting only labour and computing costs, IL costs 48\% and 69\% less than CP in the two sequences when operators do other work during training, but 82\% and 7\% more when operators are idle. On the second, the choice of horizon can reverse which method is cheaper. Consider the sequence with frequent part changes, with operators idle. IL costs 30\% less than CP over the last 18 jobs, yet 7\% more over all 27. The extra cost of the first nine jobs outweighs the later savings. A plant that judged IL by its recent changeovers alone would therefore underestimate the cost of adopting IL. Taken together, these results show when IL pays: operators must be able to spend enough of the training time on other work. The required share is 63\% in the sequence with frequent position changes, but only 9\% in the sequence with frequent part changes, where IL saves more labour and needs less training. Plants can apply the same calculation to their own operators and programs before they invest in IL.

We believe that this paper contributes to two streams of research and to manufacturing practice. First, we contribute to the literature on the cost of manufacturing flexibility. This literature uses changeover time as a measure of flexibility (Ettlie and Penner-Hahn 1994) and as an input to automation cost models (Barravecchia, Mastrogiacomo, and Franceschini 2023). We advance this literature by showing that a reduction in operator time can coexist with an increase in changeover time, by costing the two times separately over a sequence of changeovers, and by showing that a method that is cheaper on later jobs can still be more expensive over the whole sequence. Second, we contribute to the literature on robot learning. This literature distinguishes the time a person spends teaching a robot from the time the robot takes to learn (Johns 2022), but it mainly compares learning methods with one another. We extend this literature by measuring both times against CP, the method that manufacturers already use. Third, we contribute to manufacturing practice by providing break-even conditions that a plant can evaluate before it invests in IL. The conditions take the operator time and training time of IL in our experiment as given. A plant can compare them with three numbers of its own: the time it takes to adapt an existing program (Mabkhot et al. 2026), the share of training time its operators can spend on other work, and the value of an hour of cell time.

The rest of this paper is organised as follows. Section~2 reviews related work. Section~3 describes the robot cell, the experimental design and the analysis. Section~4 reports the results on operator time and changeover time, and Section~5 presents the economic analysis. Section~6 discusses the findings, and Section~7 concludes.

\section{Related work}

\subsection{The time required to program a robot}

The time an operator needs to program a robot has long been a concern in small-batch production (Antonelli, Astanin, and Bruno 2016), and better tools can shorten programming time considerably. For example, Stenmark, Haage, and Topp (2017) showed that an expert using an icon-based lead-through tool completed the tasks in one fifth of the time required with traditional tools. Similarly, Sarivan, Madsen, and Wæhrens (2024) showed that generating a welding program from product, process and resource models reduced engineering time by about 80\% for a single product.

Speed is not the only criterion, however, because a method can offer benefits in return for the operator's time. One benefit is a better path. For example, Dall'Alba and Boriero (2025) found that gamepad teleoperation took longer than kinesthetic teaching but produced shorter paths and lower interaction forces. Similarly, Babcinschi et al. (2025) used recorded demonstrations of adhesive application and welding to generate programs offline with paths within the required tolerances. Another benefit is time saved in later use. For example, Villagrossi et al. (2023) found in experiments with 22 non-expert users that a task-oriented interface took longer to learn than a teach pendant but reduced programming time. The authors suggest that daily use on tasks with repetitive actions can recover the additional learning time.

IL raises a new question for research on robot programming. With the methods above, the robot can perform the task once the operator has finished the program. Under IL, a policy must be trained after the operator has demonstrated the task. IL may therefore reduce the operator's work and still delay the moment at which the cell is ready. How much operator time IL saves, and how much changeover time IL adds, remains an open question.

We address the question by measuring operator time and changeover time for IL and CP on the same jobs and against the same acceptance criterion. Following the suggestion of Villagrossi et al. (2023) that repeated use can recover the time invested at the start, we also track both methods over successive jobs.

\subsection{Robot learning}

Studies on robot learning have asked how quickly a robot can be taught (Chen et al. 2026; Johns 2022; Mandlekar et al. 2023; Muppidi et al. 2026) and what learned policies can achieve compared with engineered solutions (Hausdörfer et al. 2026; He et al. 2026; Herzog et al. 2023). Teaching speed matters because learning from demonstration, in which an operator specifies a task by example rather than by code (Ravichandar et al. 2020), is a promising approach for industrial manipulators whose tasks change often (Barekatain, Habibi, and Voos 2024). To assess teaching speed, Johns (2022) proposed two separate measures, human time and clock time, and subsequent studies have reported one or both. On human time, Mandlekar et al. (2023) measured how assistance from a task and motion planner affected the time needed to collect demonstrations. On clock time, Muppidi et al. (2026) followed the entire process from powering on the robot to reliable task execution and reported 17 to 40 minutes for seven of nine tasks. In other settings, teaching took hours rather than minutes. For example, collecting demonstrations and fine-tuning a policy took 4.0 to 4.9 hours per task for the baselines in Chen et al. (2026), and Hausdörfer et al. (2026) reported 2 to 3.2 hours of data collection per task.

Once trained, learned policies can outperform engineered solutions. For example, Herzog et al. (2023) found that a learned policy sorted 84\% of objects correctly, compared with 71\% for a scripted policy that had undergone further engineering. Similarly, Hausdörfer et al. (2026) found that adding learned policies to pose estimation and motion planning raised the average success rate from 55\% to 96\%. The two approaches also differ in preparation. He et al. (2026) estimate that a new task requires about 100 demonstrations for a learned policy but thousands of labelled images for a classical pipeline. Learned policies have also reached the factory floor. For example, on a motor production line, Kim et al. (2026) used 4 to 20 minutes of real-world training data per task.

A manufacturer that considers IL, however, already has a working method, CP, and has to decide whether to replace CP. For the decision, the distinction between human time and clock time takes on an economic meaning, because an operator may be able to work elsewhere during training, whereas the cell cannot produce until the policy has been tested. The decision turns on how IL compares with CP on each of the two times, which remains to be measured. In a review of learning from demonstration for robotic deburring and polishing, Düzgün (2026) likewise calls for empirical evidence on the economic and operational benefits of the technology.

We respond to the call for evidence by applying the distinction proposed by Johns (2022) to the choice between IL and CP. Operator time and changeover time are the shop-floor counterparts of human time and clock time. Measuring both times for each method shows what a manufacturer gains and gives up by switching to IL.

\subsection{The cost of successive changeovers}

Economic models now include the cost of reprogramming a robot for a new job. For example, Barravecchia, Mastrogiacomo, and Franceschini (2023) incorporate setup time, lot size and learning effects into the economic evaluation of collaborative robots in assembly, treating robot reprogramming as one component of workstation setup. Similarly, Mabkhot et al. (2026) develop a graph-based method for estimating the effort required to adapt control programs in cyber-physical production systems, and they translate indices of adaptation complexity into estimates of engineering time and cost. For robot learning, Wang et al. (2026) used hourly prices of teleoperation and GPU time to compare the costs of manual and automated data generation.

A changeover also interrupts production, and shortening the interruption is a goal both of reconfigurable manufacturing systems (Koren et al. 1999) and of changeover improvement methods. The best-known improvement method, single-minute exchange of die (SMED), seeks improvement primarily by moving changeover tasks to times when the equipment is still running (McIntosh et al. 2000). Digital tools can serve the same goal. For example, Dimosthenopoulos et al. (2025) report an industrial case in which a digital twin could reduce a workstation changeover from about two weeks to one or two days.

Successive changeovers are not independent, because experience carries over from one job to the next. Experience can reduce production time even when a plant handles several products (Egelman et al. 2017). Robot learning has an analogous notion. In continual imitation learning, forward transfer describes the contribution of prior learning to performance on the next task, measured as a gain in success rate (Wan et al. 2023). How much carries over depends on what changes between jobs and on how varied the training data are. For example, Xie et al. (2023) found that a change in camera position reduced success more than a change in background, and Lin et al. (2025) found that diversity in objects and environments mattered more for generalisation than the number of demonstrations.

Under IL, cost, interruption and experience become closely linked. Because the policy is trained after the operator has finished, the operator and the cell are occupied for different lengths of time, and a low hourly price of compute can coexist with a high cost of lost production. Because each policy builds on the preceding one, the cost of a job also depends on the preceding jobs. What a sequence of changeovers costs under IL, and under what conditions IL costs less than CP, remains an open question.

To answer this question, we value operator time, GPU time and cell time separately, using hourly prices as in Wang et al. (2026), and add up the costs from the first changeover to the last. Adding up the costs matters for CP as well, because the library of taught positions grows with each job. What can be reused depends on what changes. In our setting, a change in place position leaves a previously learned grasp, or a set of pick waypoints, usable, whereas a change of part can require a different grasp even at a familiar position. We therefore compare two sequences that present the same parts and positions in different orders. The comparison shows whether later savings recover the initial expenditure.

\section{Materials and methods}

To compare IL and CP, we conducted an experiment in which operators repeatedly prepared one robot cell for a new job. Each job combined a part, a pick position and a place position, and a new job changed at least one of the three. Both methods completed the same 27 jobs in two sequences, which differ in what changes most often. For each job, we measured how long operators worked and how long the cell took to become ready.

\subsection{Experimental setup}

The task was to pick a part from a fitted recess and release it into a box (Figure~1). The three parts were a cylindrical pin, a rectangular pin and a gear. Because the recess located each part precisely, grasping required accuracy, whereas the 40 mm opening of the box tolerated larger errors in placement. Both methods performed the task on the same robot cell, which was built around an AM-ARM200, an open-source, 3D-printed manipulator with six degrees of freedom, a single-axis gripper, a reach of 52 cm and a nominal payload of 1 kg (Li and Wu 2026).

\begin{figure}[!htbp]
\centering
\includegraphics[width=0.820\textwidth]{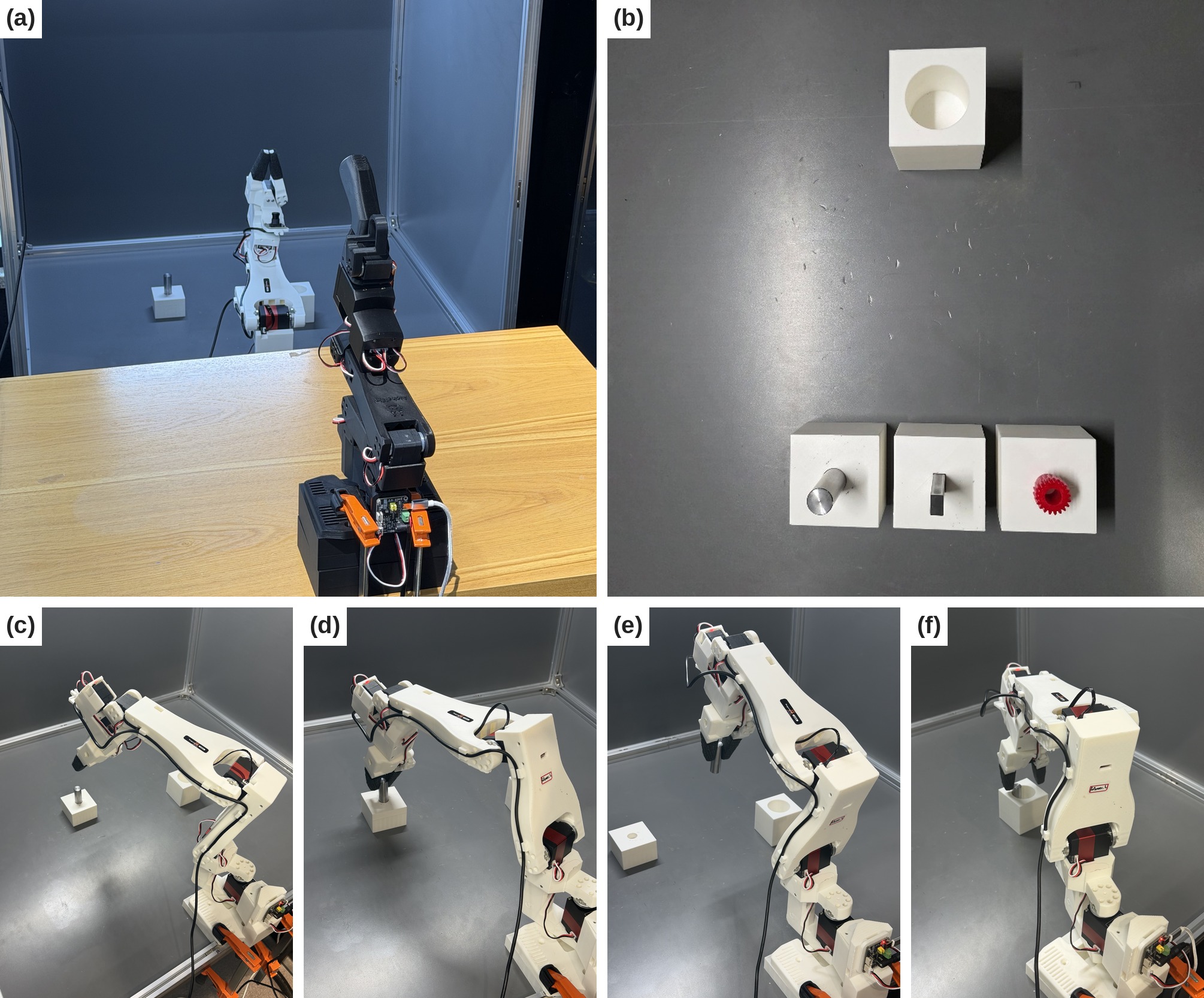}
\caption{The experimental cell. (a) Robot and leader arm. (b) Parts in their holders and the receiving box. (c)--(f) Approach, grasp, transfer and release.}
\label{fig1}
\end{figure}

Under CP, operators taught the robot by lead-through. They released the motor torque, moved the arm by hand to each waypoint and saved the joint angles. The programs then replayed the taught waypoints open-loop, without camera input. For each job, operators copied the task file of an earlier job and changed only the entries affected by the new configuration. A new place position required three place waypoints, a new pick position required three pick waypoints, and a new part required a gripper closing value suited to that part. Operators retrieved previously taught waypoints whenever these were available. Once all the relevant waypoints were on record, operators could therefore assemble a task file without any further teaching.

Under IL, operators demonstrated the task, and a policy was trained on the demonstrations. The policies used Action Chunking with Transformers (Zhao et al. 2023). Operators gave the demonstrations by teleoperating the robot with its leader arm, and the policy received images from an overhead camera and a wrist camera. The policies were trained on an NVIDIA DGX Spark. The first job in each sequence used ten demonstrations. For every later job, the preceding policy was fine-tuned on demonstrations of the new configuration only. Operators chose the number of demonstrations and the number of training epochs for each job. Operators reduced the number of epochs as the number of demonstrations fell, because long training runs on a few demonstrations overfit. Training runs ranged from 2 to 15 epochs.

The following conditions were the same under both methods, so that the comparison reflects how the robot was reconfigured. Both methods handled the same parts, completed the same jobs in the same order, built on their own earlier work and had to meet the same acceptance criterion (Section~3.2). Appendix~A gives the hardware and training specifications.

\subsection{Experimental design and procedure}

We designed the experiment to compare the two methods on the same jobs and over successive jobs. We combined each of the three parts with three pick positions and three place positions, which gave 27 configurations. We refer to each configuration in a sequence as a job and to the work of making the cell ready for a job as a reconfiguration, or changeover. Both methods completed all 27 jobs in each of two sequences (Figure~2). The sequences differ in what changes most often, because what can be reused depends on what changes. In the position-varying sequence, the place position changed on every job, the pick position every three jobs and the part every nine. In the part-varying sequence, the part changed on every job, the place position every three jobs and the pick position every nine. With two methods and two sequences, the design yielded 108 reconfigurations.

\begin{figure}[!htbp]
\centering
\includegraphics[width=0.945\textwidth]{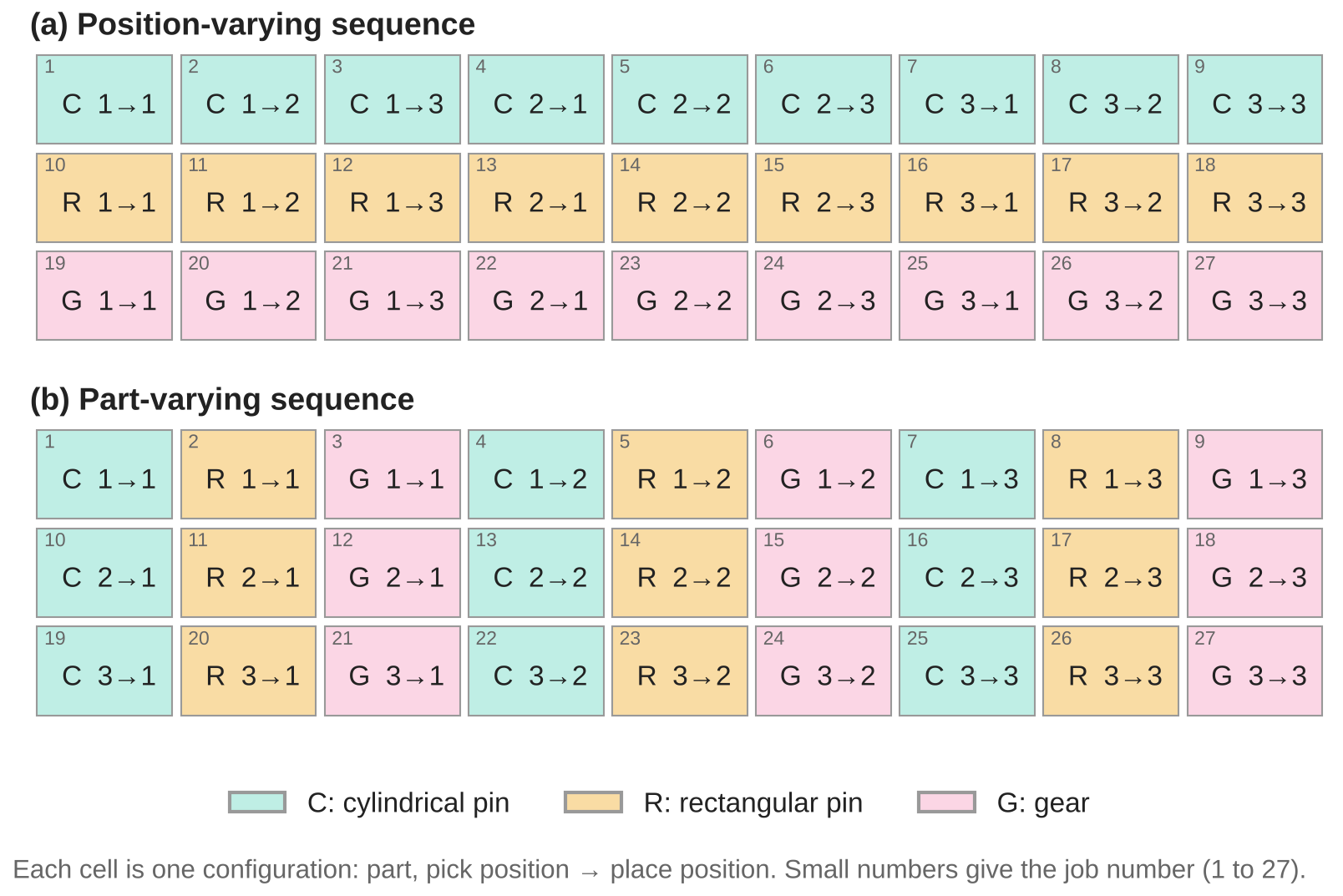}
\caption{Order of the 27 configurations in each sequence. The letter identifies the part. The numbers on either side of the arrow give the pick and place positions. Both methods followed each sequence.}
\label{fig2}
\end{figure}

Each reconfiguration started from the state reached at the end of the preceding job, so that both methods could build on earlier work. We considered the cell ready for a job once the robot had completed three consecutive successful pick-and-place trials for the new configuration, and we refer to this condition as the acceptance criterion.

After preparing the cell, operators either adapted the program or collected demonstrations and trained the policy, and then tested the robot (Figure~3). A failed trial reset the count of consecutive successes. After a failed trial under CP, the operator revised the waypoint concerned. Under IL, the operator usually repeated the trial with the same policy, although two jobs required a second training run, one of them with five additional demonstrations.

\begin{figure}[!htbp]
\centering
\includegraphics[width=0.933\textwidth]{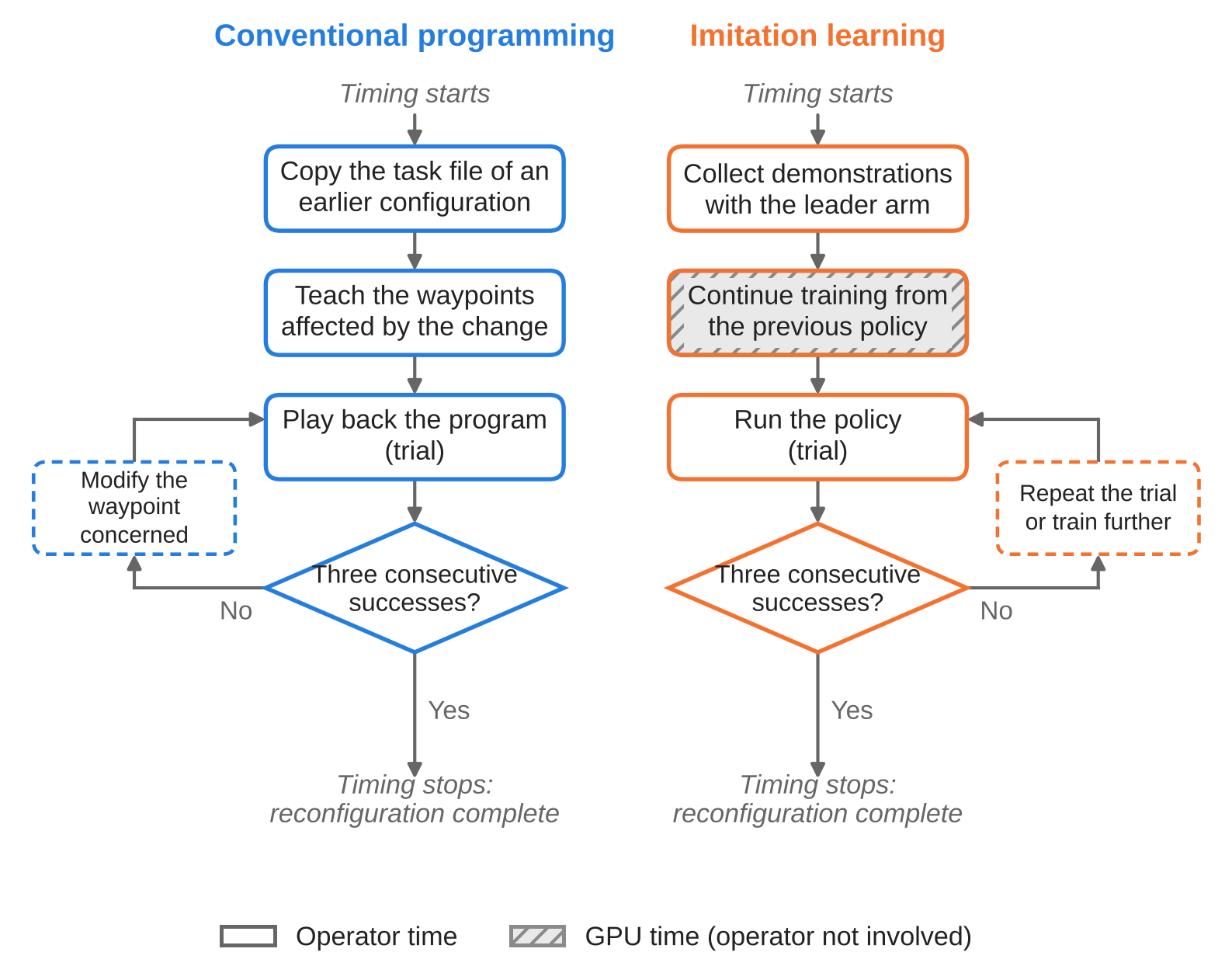}
\caption{Reconfiguration under conventional programming and under imitation learning. Dashed boxes show actions following failure. Hatching marks training time, during which the operator did not intervene.}
\label{fig3}
\end{figure}

Four operators with no previous experience of either method carried out the work and completed 40, 31, 31 and 6 reconfigurations. The operator changed between one and six times within a sequence. Under IL, the position-varying sequence was run before the part-varying sequence. Operators did no other work during training. Waiting was a condition of the experiment, not a requirement of IL, and Section~5 therefore also evaluates cases in which operators do other work during training.

\subsection{Measures}

We measured three times for each reconfiguration: operator time, GPU time and changeover time. A purpose-built application recorded the time spent on each activity until the third consecutive success. Operator time, \textit{H}, is the time of active work. We calculate operator time as the sum of the recorded times for preparing the cell, teaching and editing the program or collecting demonstrations, making modifications after a failed trial, and running the trials. Operator time excludes the time operators spent waiting for training. GPU time, \textit{G}, is the duration of policy training. Changeover time, \textit{T}, is the sum of operator time and GPU time, because active work and training did not overlap. Changeover time is therefore \textit{T} = \textit{H} + \textit{G} under IL and \textit{T} = \textit{H} under CP. Because policies were neither trained in advance nor trained on a second cell, the cell was unavailable for production throughout the changeover time. We therefore refer to changeover time as cell time when we assign it a value in Section~5.

We also recorded the numbers of trials, failures and demonstrations. A trial is one execution that was judged a success or a failure. Executions in which judging had been started at the wrong moment or the part had not been positioned correctly were voided and are not counted as trials.

Three sets of variables describe each job. Order is the position of the job in the sequence, from 1 to 27. Three switch indicators equal one when the part, the pick position or the place position differs from that of the previous job. Operator experience is the logarithm of one plus the number of jobs the operator had previously completed with the same method.

For the economic comparison, we calculate cost by valuing operator time, GPU time and cell time at hourly prices. Section~5 gives the cost equation and the prices.

\subsection{Analysis}

To test whether operator time and changeover time differ between the methods, we paired each job under IL with the job of the same configuration and sequence under CP. We tested the paired differences with the Wilcoxon signed-rank test, because the recorded times were right-skewed. To examine how times changed over a sequence, we fitted

\begin{equation}
y_i = \beta_0 + \beta_1 \mathrm{IL}_i + \beta_2 \mathrm{Order}_i + \beta_3 (\mathrm{IL}_i \times \mathrm{Order}_i) + \gamma^{\top} \mathbf{S}_i + \delta_{c(i)} + \mu_{o(i)} + \varepsilon_i
\end{equation}

\noindent where \textit{y} is changeover time or operator time, IL equals one for imitation learning, \textbf{S} contains the three switch indicators, and \ensuremath{\delta} and \ensuremath{\mu} are sequence and operator fixed effects. The coefficient \ensuremath{\beta_1} captures the difference between the methods at the start of a sequence, and \ensuremath{\beta_3} captures how the difference changes as jobs accumulate. We estimated the model by ordinary least squares both in minutes and in logarithms. In the logarithmic model, time and order are log-transformed, so that the coefficients on order are elasticities. We report \textit{t}-values based on heteroskedasticity-robust (HC3) standard errors. In a second specification, we interacted each switch indicator with the method.

To compare the two sequences, we replaced the switch indicators with an indicator for the part-varying sequence and its interaction with the method. The interaction shows whether the difference between the methods depends on the sequence. We also controlled for operator experience, and we repeated the analysis without the first job of each run.

To examine how the composition of reconfiguration time changed, we divided each sequence into three phases of nine jobs (early, middle and late). In the position-varying sequence, each phase corresponds to one part.

To compare costs, we calculated the cost of each method over the first nine jobs, the remaining 18 jobs and the complete sequence. The comparison across these periods shows whether savings on later jobs recover the initial expenditure.

\section{Results}

\subsection{Operator time and cell readiness}

We find that IL saves operator time but lengthens the changeover. Table~1 shows that CP required 11.90 minutes of operator time per job, compared with 4.37 minutes under IL, a reduction of 63\%. Changeover time, by contrast, rose by 38\%, from 11.90 to 16.42 minutes. The reason is training, which took 12.05 minutes per job on average and outweighed the 7.53 minutes of operator time saved.

\begin{table}[!htbp]
\caption{Descriptive statistics.}
\label{tab1}
\fontsize{8}{9}\selectfont\setlength{\tabcolsep}{2.5pt}\noindent
\noindent\textit{Panel~A. Distribution over all reconfigurations}\par\vskip-2pt\noindent
\begin{tabular*}{\textwidth}{@{\extracolsep{\fill}}lcccccccc@{}}\toprule
Variable & \shortstack{n} & \shortstack{Mean} & \shortstack{SD} & \shortstack{Min} & \shortstack{p25} & \shortstack{Median} & \shortstack{p75} & \shortstack{Max} \\ \midrule
Changeover time (min) & 108 & 14.16 & 15.04 & 1.58 & 6.48 & 10.61 & 14.50 & 109.95 \\
Operator time (min) & 108 & 8.13 & 8.48 & 1.48 & 3.86 & 5.75 & 10.31 & 75.48 \\
GPU time (min) & 54 & 12.05 & 15.68 & 0.00 & 2.09 & 7.77 & 14.40 & 88.32 \\
Trials & 108 & 3.48 & 1.57 & 3.00 & 3.00 & 3.00 & 3.00 & 16.00 \\
Demonstrations & 54 & 3.17 & 2.07 & 0.00 & 2.00 & 3.00 & 4.00 & 10.00 \\
\bottomrule\end{tabular*}
\vskip8pt
\noindent\textit{Panel~B. Means by method and sequence}\par\vskip-2pt\noindent
\begin{tabular*}{\textwidth}{@{\extracolsep{\fill}}lccccccc@{}}\toprule
Variable & \shortstack{CP,\\position-varying} & \shortstack{CP,\\part-varying} & \shortstack{CP,\\all} & \shortstack{IL,\\position-varying} & \shortstack{IL,\\part-varying} & \shortstack{IL,\\all} & \shortstack{All} \\ \midrule
Changeover time (min) & 11.10 & 12.69 & 11.90 & 19.61 & 13.22 & 16.42 & 14.16 \\
Operator time (min) & 11.10 & 12.69 & 11.90 & 5.21 & 3.53 & 4.37 & 8.13 \\
GPU time (min) & 0.00 & 0.00 & 0.00 & 14.41 & 9.69 & 12.05 & 6.03 \\
Trials & 3.67 & 3.74 & 3.70 & 3.37 & 3.15 & 3.26 & 3.48 \\
Demonstrations & -- & -- & -- & 3.74 & 2.59 & 3.17 & -- \\
N & 27 & 27 & 54 & 27 & 27 & 54 & 108 \\
\bottomrule\end{tabular*}

\vskip5pt\noindent\fontsize{8}{9}\selectfont\textit{Note}: The unit of observation is one reconfiguration. CP = conventional programming; IL = imitation learning. Under imitation learning, changeover time is the sum of operator time and GPU time. GPU time and demonstrations in Panel~A are reported for imitation learning only. A reconfiguration that passed without additional demonstrations has zero demonstrations.
\end{table}

However, the averages conceal a difference between the saving and the delay. The saving was widespread, whereas the delay was concentrated in a few jobs. Figure~4 shows that IL saved operator time in 53 of the 54 pairs, with a median saving of 5.76 minutes (Wilcoxon signed-rank test, \textit{p} \ensuremath{<} 0.001). The cell was ready sooner in only 26 pairs, because in the other 27 pairs with a saving, training took at least as long as the operator time saved. Nevertheless, the additional changeover time had a median of only 0.29 minutes (\textit{p} = 0.017), against a mean of 4.52 minutes, because a few long training runs accounted for much of the delay.

\begin{figure}[!htbp]
\centering
\includegraphics[width=1.000\textwidth]{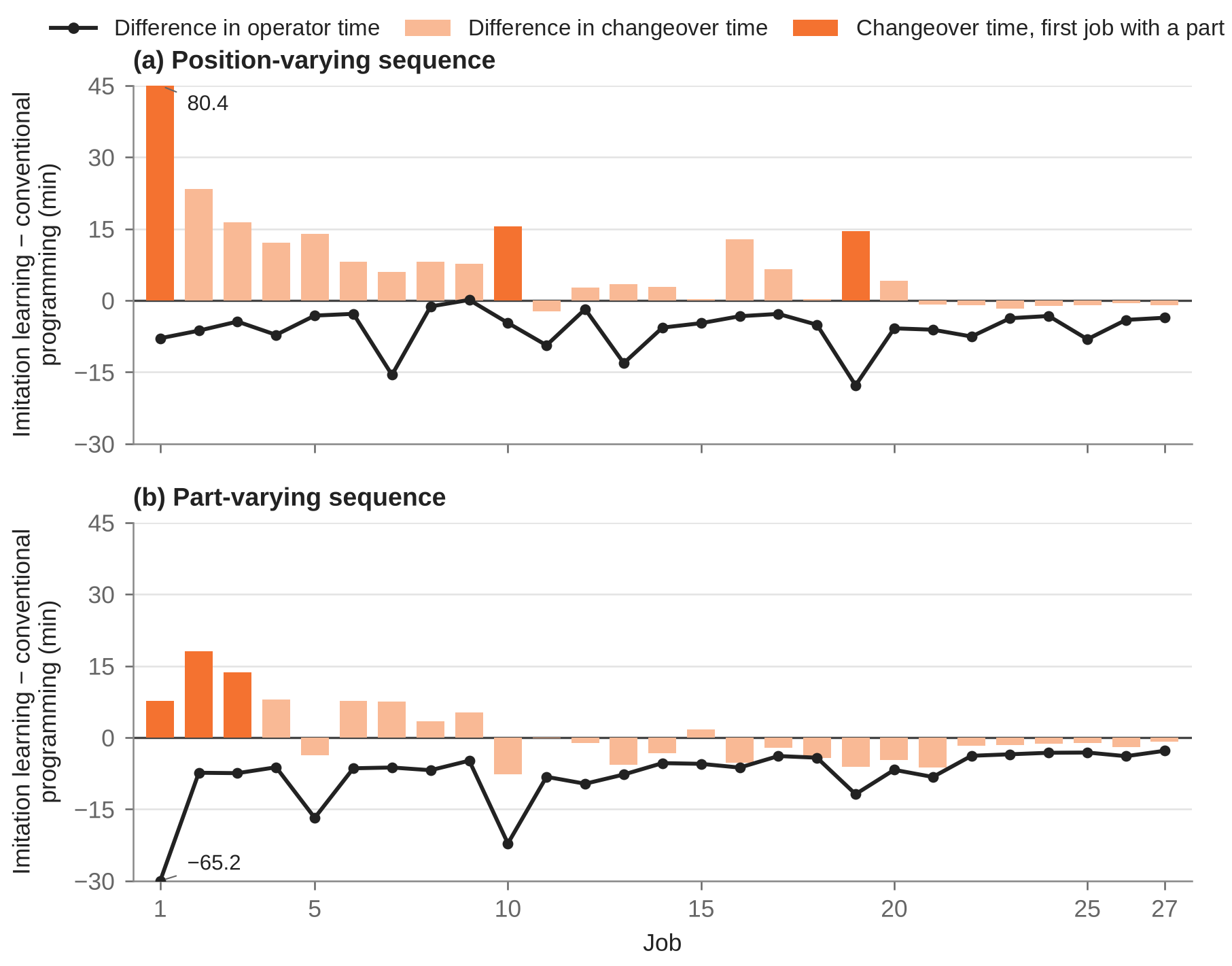}
\caption{Paired differences in operator and changeover time, calculated as imitation learning minus conventional programming. Dark bars mark the first job with each part. Labels give values outside the plotted range of \ensuremath{-}30 to 45 minutes.}
\label{fig4}
\end{figure}

One might ask whether IL saves labour only because CP requires operators to teach new waypoints. We find that the saving remained even when CP needed no new waypoints. In the part-varying sequence, 12 jobs involved no new teaching under CP, and IL still took less operator time on all 12, with an average of 2.35 minutes against 6.78 minutes. In the last six jobs of the sequence, for example, preparing the task file under CP took only 1.9 to 2.5 minutes, but the whole reconfiguration still took 5.0 to 5.7 minutes. Nor does the saving depend on the first job of each run. With the first jobs excluded, the mean saving was 6.42 minutes, and operator time was lower in 51 of 52 pairs.

The labour saving could also come at the expense of reliability. However, failed trials were infrequent under both methods. Table~2 shows that most jobs met the acceptance criterion within the first three trials. We recorded nine failed trials under IL and 29 under CP, and 13 of the latter occurred on a single job, the first of the part-varying sequence, which took 75.5 minutes.

\begin{table}[!htbp]
\caption{Trials until the acceptance criterion was met.}
\label{tab2}
\fontsize{8}{9}\selectfont\setlength{\tabcolsep}{2.5pt}\noindent
\begin{tabular*}{\textwidth}{@{\extracolsep{\fill}}lcccc@{}}\toprule
Measure & \shortstack{CP,\\position-varying} & \shortstack{CP,\\part-varying} & \shortstack{IL,\\position-varying} & \shortstack{IL,\\part-varying} \\ \midrule
Share passing without a failed trial & 0.78 & 0.85 & 0.81 & 0.93 \\
Mean number of trials & 3.67 & 3.74 & 3.37 & 3.15 \\
Total failed trials & 10 & 19 & 7 & 2 \\
Reconfigurations with a failed trial & 6 & 4 & 5 & 2 \\
\bottomrule\end{tabular*}

\vskip5pt\noindent\fontsize{8}{9}\selectfont\textit{Note}: A reconfiguration passed when the task succeeded three times in succession. Each group contains 27 reconfigurations. Twelve executions in ten reconfigurations, two under conventional programming and ten under imitation learning, were voided because judging had been started at the wrong moment or the part had not been positioned correctly, and are not counted as trials.
\end{table}

\subsection{Reconfiguration time over successive jobs}

The averages above do not show how the two methods changed from job to job. We find that the delay under IL shrank as jobs accumulated, whereas the labour saving was present from the start. Figure~5 shows that operator time was lower under IL from the first job onwards and then declined at a similar rate under both methods. Changeover time, by contrast, was far higher under IL at the start, but the gap narrowed rapidly as the sequences progressed.

\begin{figure}[!htbp]
\centering
\includegraphics[width=1.000\textwidth]{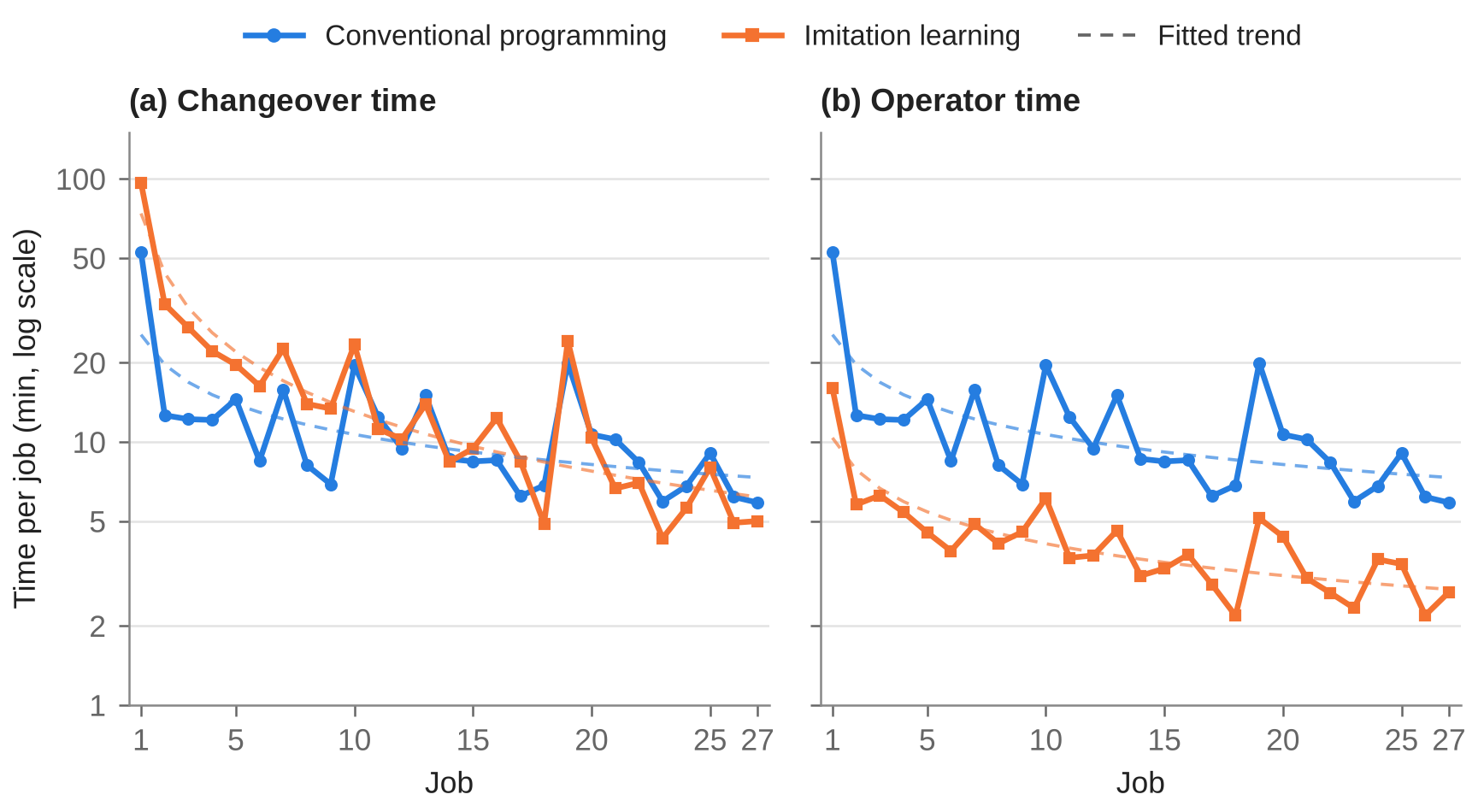}
\caption{Changeover time and operator time by job, averaged across the two sequences. Solid lines show observed times and dashed lines the fitted log--log trends. The vertical scale is logarithmic.}
\label{fig5}
\end{figure}

The gap narrowed mainly because training became shorter. Figure~6 shows that, under IL, average training time fell from 23.31 minutes in the first nine jobs to 5.17 minutes in the last nine, and this fall accounted for most of the decline in changeover time. Operators also needed fewer demonstrations. On jobs that required new demonstrations, the number fell to two in the position-varying sequence and to one in the part-varying sequence, and on one job in the part-varying sequence the preceding policy met the criterion without any further demonstrations or training. Under CP, the reductions were smaller. Teaching and editing fell from 7.57 to 4.26 minutes and trials from 5.10 to 3.87 minutes over the same jobs.

\begin{figure}[!htbp]
\centering
\includegraphics[width=1.000\textwidth]{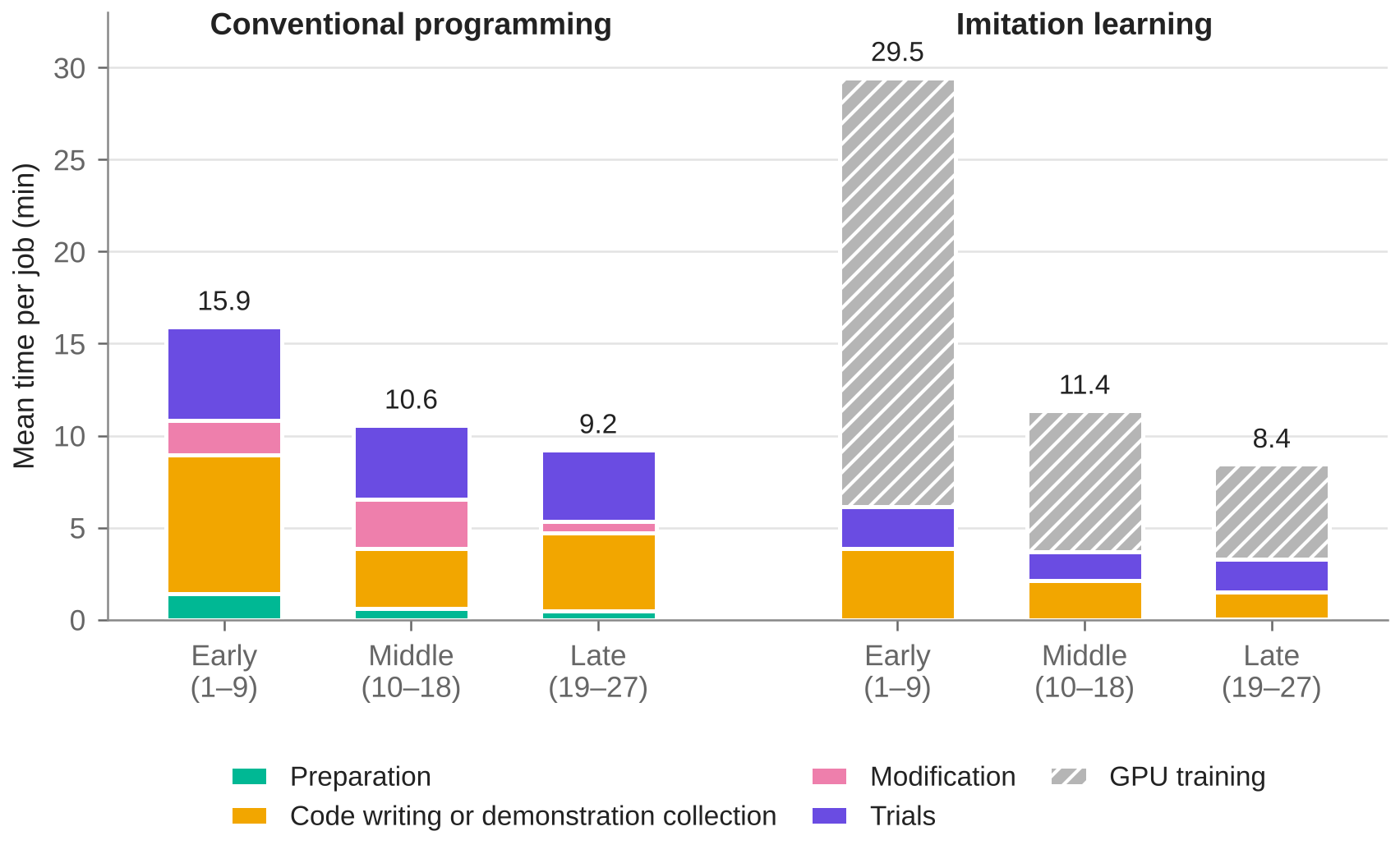}
\caption{Mean time per job by activity and method. Each phase covers nine consecutive jobs in each sequence. Code writing comprises teaching waypoints and editing the task file.}
\label{fig6}
\end{figure}

The regression estimates confirm that changeover time started higher under IL but fell faster (Table~3). In the logarithmic model, each doubling of the job number shortened changeover time by about 22\% under CP and by about 43\% under IL, which corresponds to elasticities of \ensuremath{-}0.35 and \ensuremath{-}0.81 (Panel~A, column~3). As a result, the fitted values of the two methods converged at about job~14 in the logarithmic model and at about job~18 in the model in minutes. For operator time, by contrast, the fitted difference was already about 54\% in favour of IL at the first job, and the slopes of the two methods differed little (Panel~B, column~3). Appendix~B reports the estimates without the first job of each run. These estimates imply that a manufacturer that adopts IL saves labour immediately but faces the longest delays on the first jobs.

\begin{table}[!htbp]
\caption{Regressions of time on method, order, and switch indicators.}
\label{tab3}
\fontsize{8}{9}\selectfont\setlength{\tabcolsep}{2.5pt}\noindent
\noindent\textit{Panel~A. Changeover time}\par\vskip-2pt\noindent
\begin{tabular*}{\textwidth}{@{\extracolsep{\fill}}lcccc@{}}\toprule
Variable & \shortstack{(1)\\Level} & \shortstack{(2)\\Level} & \shortstack{(3)\\Log} & \shortstack{(4)\\Log} \\ \midrule
IL & 16.53\textsuperscript{**} (2.01) & 23.96 (1.18) & 1.22\textsuperscript{***} (3.24) & 1.19\textsuperscript{**} (2.33) \\
Order & \ensuremath{-}0.39\textsuperscript{**} (\ensuremath{-}1.97) & \ensuremath{-}0.44\textsuperscript{**} (\ensuremath{-}2.40) & \ensuremath{-}0.35\textsuperscript{***} (\ensuremath{-}3.16) & \ensuremath{-}0.37\textsuperscript{***} (\ensuremath{-}3.61) \\
IL \ensuremath{\times} Order & \ensuremath{-}0.90\textsuperscript{**} (\ensuremath{-}2.02) & \ensuremath{-}0.82\textsuperscript{**} (\ensuremath{-}2.26) & \ensuremath{-}0.46\textsuperscript{***} (\ensuremath{-}3.19) & \ensuremath{-}0.46\textsuperscript{***} (\ensuremath{-}3.55) \\
Part switch & \ensuremath{-}17.08 (\ensuremath{-}1.10) & \ensuremath{-}12.46 (\ensuremath{-}0.67) & \ensuremath{-}0.06 (\ensuremath{-}0.15) & 0.08 (0.16) \\
Pick switch & 11.63\textsuperscript{***} (3.18) & 10.42\textsuperscript{**} (2.21) & 0.70\textsuperscript{***} (5.58) & 0.66\textsuperscript{***} (3.61) \\
Place switch & \ensuremath{-}10.31\textsuperscript{*} (\ensuremath{-}1.73) & \ensuremath{-}6.86 (\ensuremath{-}1.20) & \ensuremath{-}0.11 (\ensuremath{-}1.07) & \ensuremath{-}0.21 (\ensuremath{-}1.28) \\
IL \ensuremath{\times} Part switch &  & \ensuremath{-}8.74 (\ensuremath{-}0.71) &  & \ensuremath{-}0.23 (\ensuremath{-}0.88) \\
IL \ensuremath{\times} Pick switch &  & 2.40 (0.34) &  & 0.07 (0.28) \\
IL \ensuremath{\times} Place switch &  & \ensuremath{-}6.87 (\ensuremath{-}0.54) &  & 0.22 (0.84) \\
Sequence fixed effect & Yes & Yes & Yes & Yes \\
Operator fixed effects & Yes & Yes & Yes & Yes \\
Observations & 108 & 108 & 108 & 108 \\
R\textsuperscript{2} & 0.47 & 0.48 & 0.72 & 0.74 \\
\bottomrule\end{tabular*}
\vskip8pt
\noindent\textit{Panel~B. Operator time}\par\vskip-2pt\noindent
\begin{tabular*}{\textwidth}{@{\extracolsep{\fill}}lcccc@{}}\toprule
Variable & \shortstack{(1)\\Level} & \shortstack{(2)\\Level} & \shortstack{(3)\\Log} & \shortstack{(4)\\Log} \\ \midrule
IL & \ensuremath{-}12.06\textsuperscript{**} (\ensuremath{-}2.42) & \ensuremath{-}16.10 (\ensuremath{-}1.32) & \ensuremath{-}0.79\textsuperscript{**} (\ensuremath{-}2.07) & \ensuremath{-}0.78 (\ensuremath{-}1.51) \\
Order & \ensuremath{-}0.46\textsuperscript{**} (\ensuremath{-}2.35) & \ensuremath{-}0.44\textsuperscript{***} (\ensuremath{-}2.64) & \ensuremath{-}0.36\textsuperscript{***} (\ensuremath{-}3.41) & \ensuremath{-}0.37\textsuperscript{***} (\ensuremath{-}3.88) \\
IL \ensuremath{\times} Order & 0.29 (1.11) & 0.25 (1.23) & \ensuremath{-}0.08 (\ensuremath{-}0.58) & \ensuremath{-}0.06 (\ensuremath{-}0.49) \\
Part switch & \ensuremath{-}10.66 (\ensuremath{-}0.86) & \ensuremath{-}12.49 (\ensuremath{-}0.77) & \ensuremath{-}0.08 (\ensuremath{-}0.24) & 0.07 (0.15) \\
Pick switch & 6.92\textsuperscript{**} (2.53) & 10.49\textsuperscript{**} (2.51) & 0.54\textsuperscript{***} (4.81) & 0.68\textsuperscript{***} (4.02) \\
Place switch & \ensuremath{-}3.46\textsuperscript{*} (\ensuremath{-}1.76) & \ensuremath{-}6.68 (\ensuremath{-}1.34) & \ensuremath{-}0.08 (\ensuremath{-}0.80) & \ensuremath{-}0.18 (\ensuremath{-}1.20) \\
IL \ensuremath{\times} Part switch &  & 3.52 (0.47) &  & \ensuremath{-}0.26 (\ensuremath{-}1.12) \\
IL \ensuremath{\times} Pick switch &  & \ensuremath{-}7.15\textsuperscript{*} (\ensuremath{-}1.85) &  & \ensuremath{-}0.27 (\ensuremath{-}1.37) \\
IL \ensuremath{\times} Place switch &  & 6.42 (0.86) &  & 0.21 (0.90) \\
Sequence fixed effect & Yes & Yes & Yes & Yes \\
Operator fixed effects & Yes & Yes & Yes & Yes \\
Observations & 108 & 108 & 108 & 108 \\
R\textsuperscript{2} & 0.48 & 0.51 & 0.79 & 0.81 \\
\bottomrule\end{tabular*}

\vskip5pt\noindent\fontsize{8}{9}\selectfont\textit{Note}: In columns~(1) and (2) time is in minutes and Order enters in levels; in columns~(3) and (4) time and Order are log-transformed. IL equals one for imitation learning. In the logarithmic specifications the coefficient on IL is the difference in log time at the first job, where log Order is zero. Part switch, Pick switch, and Place switch equal one when the part, the pick position, or the place position differs from that of the previous job. t-values based on heteroskedasticity-robust (HC3) standard errors are in parentheses. \textsuperscript{*}, \textsuperscript{**}, and \textsuperscript{***} denote significance at the 10\%, 5\%, and 1\% levels.
\end{table}

Changeover time depends not only on how many jobs came before but also on what changes between jobs. Among the switch indicators in Table~3, a change of pick position coincided with longer changeovers. For CP, the estimated increase in changeover time was 94\% (Panel~A, column~4), and the increase was similar under IL. Because what changes between jobs matters, we next compare the two sequences.

\subsection{Cumulative time across the two sequences}

We find that finishing sooner on most jobs did not make IL faster over a whole sequence. Figure~7 shows that, in the part-varying sequence, IL finished sooner on 18 of 27 jobs and nevertheless took 14 minutes longer overall. The first nine jobs put the cell 68 minutes behind CP, and the remaining 18 recovered all but 14 minutes of that delay. In the position-varying sequence, by contrast, IL accumulated a delay of 176 minutes over the first nine jobs and then lost a further 54 minutes over the remaining 18, so that the final delay was 230 minutes.

\begin{figure}[!htbp]
\centering
\includegraphics[width=1.000\textwidth]{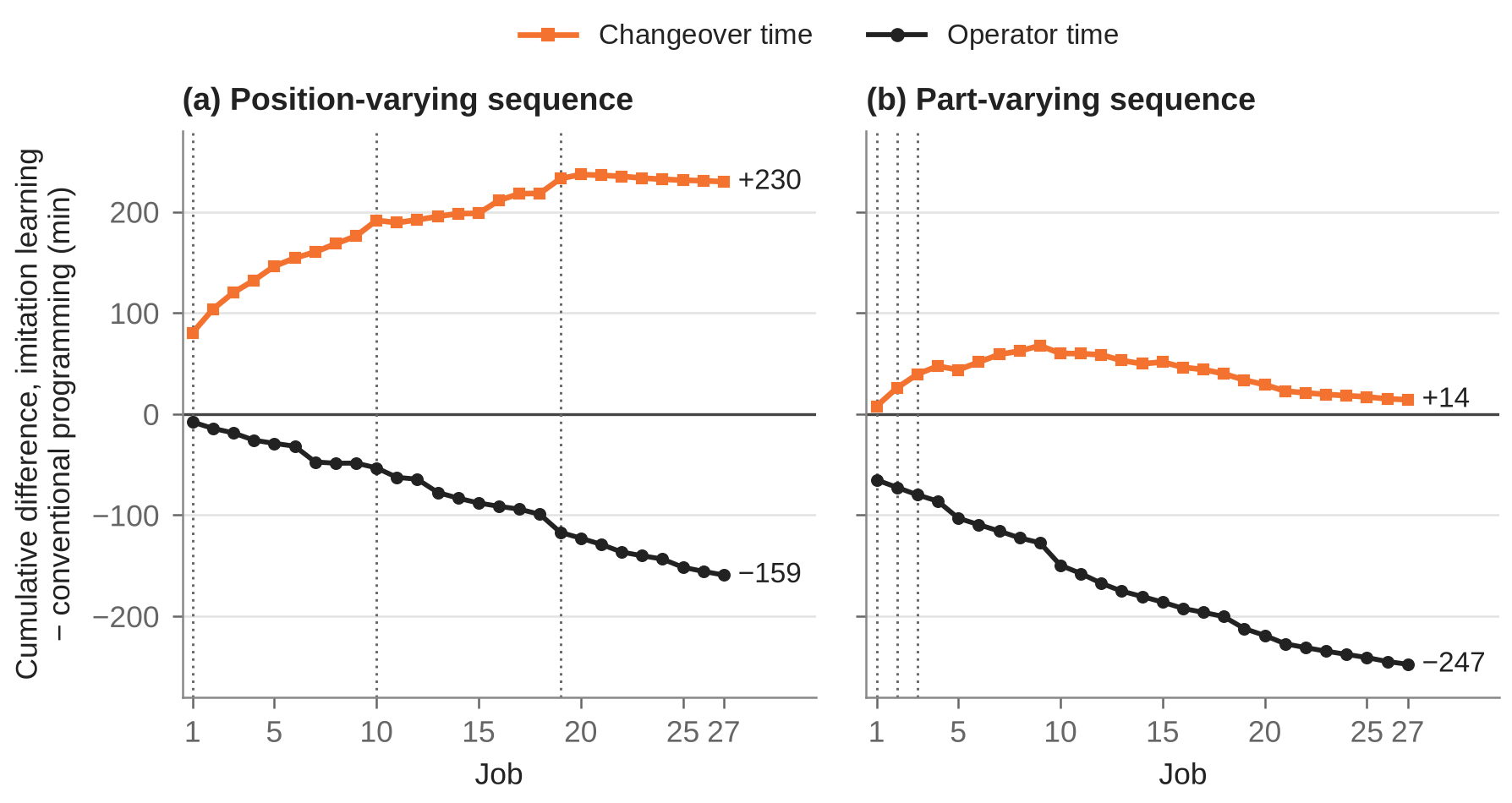}
\caption{Cumulative differences in changeover and operator time. Positive values indicate more time under imitation learning. Dotted lines mark the first appearance of each part. The labels at the right give totals in minutes.}
\label{fig7}
\end{figure}

The recovery differed because IL became the faster method at different points in the two sequences. Figure~8 shows that, when the part changed on every job, IL was faster on every job from job~16 onwards, and over the last nine jobs it averaged 4.58 minutes against 7.43 minutes for CP. In the position-varying sequence, IL was consistently faster only from job~21 onwards, and the advantage remained below two minutes per job. As a result, IL still took longer when averaged over the last nine jobs, at 12.30 minutes against 11.02 minutes.

\begin{figure}[!htbp]
\centering
\includegraphics[width=1.000\textwidth]{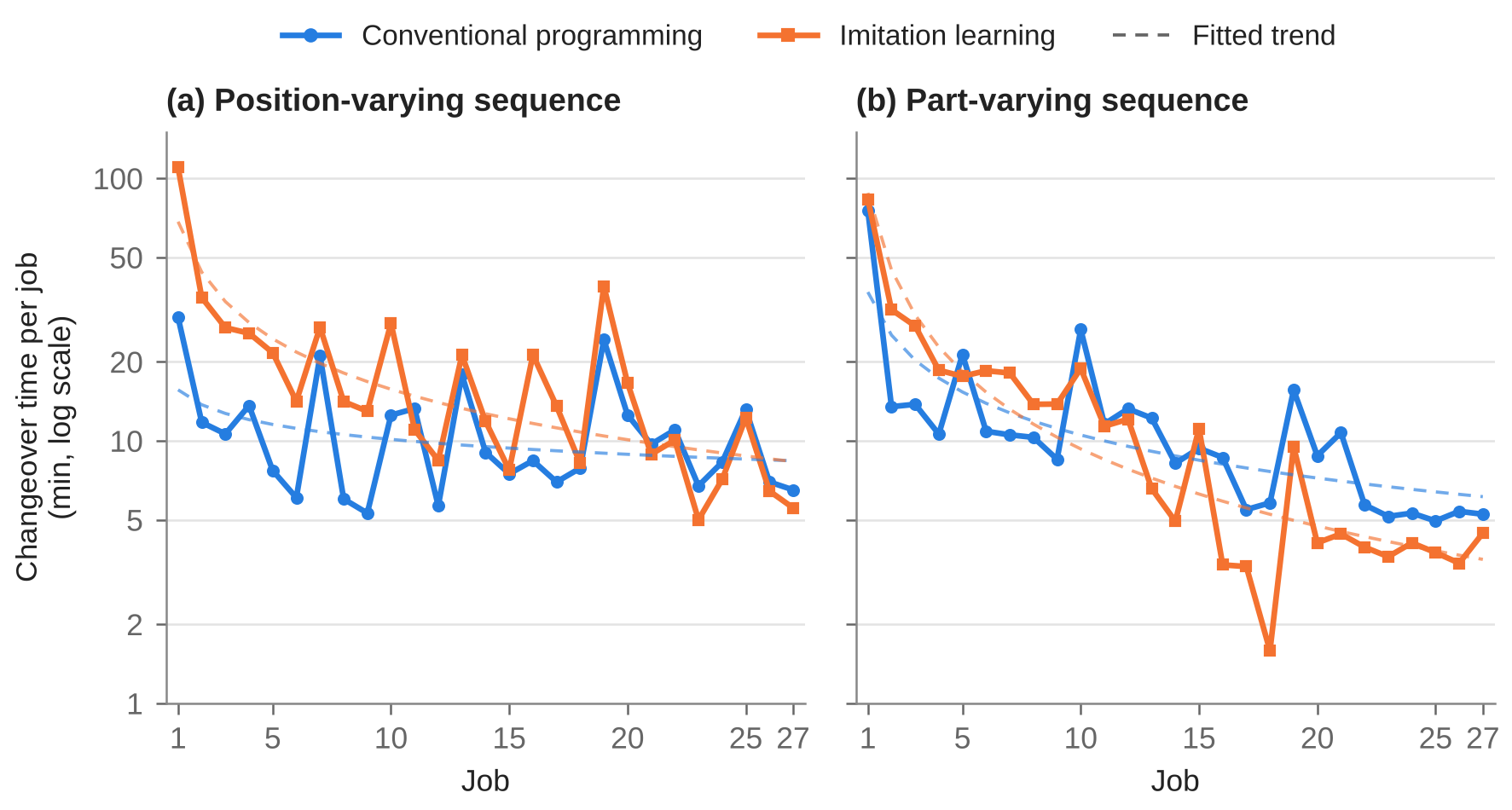}
\caption{Changeover time by job and method for each sequence. Solid lines show observed times and dashed lines the fitted log--log trends. Both panels use the same logarithmic scale.}
\label{fig8}
\end{figure}

One likely reason for the difference is when each new part first appeared. In the part-varying sequence, all three parts had appeared within the first three jobs. In the position-varying sequence, by contrast, the second and third parts first appeared on jobs~10 and 19, and the later delays coincided with these two jobs. Each of the two jobs required seven demonstrations, and IL took 28.0 and 38.8 minutes on them, which was 15.5 and 14.6 minutes longer than CP. The pattern suggests that IL loses time when a new part has to be learned, and that introducing all parts early leaves more jobs over which to recover the lost time.

The regression estimates confirm the difference between the sequences (Table~4). The ratio of changeover time under IL to changeover time under CP was about 41\% lower in the part-varying sequence than in the position-varying sequence (column~3), and the estimate changed little when we controlled for operator experience (column~5). Operator time showed a similar pattern. Under IL, the part-varying sequence also required 33\% less training time and 1.15 fewer demonstrations per job on average (Table~1). Taken together, the results in this section show that IL saves operator time on almost every job, but that the delay depends on how many jobs came before and on the order in which parts appear.

\begin{table}[!htbp]
\caption{Regressions comparing the position-varying and part-varying sequences.}
\label{tab4}
\fontsize{7}{8.4}\selectfont\setlength{\tabcolsep}{2.5pt}\noindent
\begin{tabular*}{\textwidth}{@{\extracolsep{\fill}}>{\raggedright\arraybackslash}p{2.3cm}ccccc@{}}\toprule
Variable & \shortstack{(1)\\Changeover\\time} & \shortstack{(2)\\Operator\\time} & \shortstack{(3)\\log(Changeover\\time)} & \shortstack{(4)\\log(Operator\\time)} & \shortstack{(5)\\log(Changeover\\time)} \\ \midrule
IL & 20.57\textsuperscript{**} (2.24) & \ensuremath{-}10.07\textsuperscript{**} (\ensuremath{-}2.42) & 1.46\textsuperscript{***} (4.23) & \ensuremath{-}0.57\textsuperscript{*} (\ensuremath{-}1.68) & 1.42\textsuperscript{***} (4.00) \\
Order & \ensuremath{-}0.55\textsuperscript{*} (\ensuremath{-}1.96) & \ensuremath{-}0.53\textsuperscript{**} (\ensuremath{-}2.04) & \ensuremath{-}0.36\textsuperscript{***} (\ensuremath{-}3.01) & \ensuremath{-}0.36\textsuperscript{***} (\ensuremath{-}3.20) & \ensuremath{-}0.40\textsuperscript{***} (\ensuremath{-}3.00) \\
IL \ensuremath{\times} Order & \ensuremath{-}0.86\textsuperscript{*} (\ensuremath{-}1.85) & 0.30 (1.16) & \ensuremath{-}0.45\textsuperscript{***} (\ensuremath{-}3.21) & \ensuremath{-}0.07 (\ensuremath{-}0.53) & \ensuremath{-}0.43\textsuperscript{***} (\ensuremath{-}2.92) \\
Part-varying sequence & 1.95 (0.48) & 2.05 (0.68) & \ensuremath{-}0.04 (\ensuremath{-}0.25) & 0.07 (0.42) & \ensuremath{-}0.09 (\ensuremath{-}0.47) \\
IL \ensuremath{\times} Part-varying sequence & \ensuremath{-}8.38\textsuperscript{*} (\ensuremath{-}1.78) & \ensuremath{-}4.08 (\ensuremath{-}1.26) & \ensuremath{-}0.53\textsuperscript{***} (\ensuremath{-}2.74) & \ensuremath{-}0.47\textsuperscript{***} (\ensuremath{-}2.78) & \ensuremath{-}0.55\textsuperscript{***} (\ensuremath{-}2.79) \\
Operator experience &  &  &  &  & 0.06 (0.60) \\
Operator fixed effects & Yes & Yes & Yes & Yes & Yes \\
Observations & 108 & 108 & 108 & 108 & 108 \\
R\textsuperscript{2} & 0.35 & 0.37 & 0.63 & 0.74 & 0.63 \\
\bottomrule\end{tabular*}

\vskip5pt\noindent\fontsize{8}{9}\selectfont\textit{Note}: In columns~(1) and (2) time is in minutes and Order enters in levels; in columns~(3) to (5) time and Order are log-transformed. Part-varying sequence equals one for the sequence in which the part changed on every job. Operator experience is the logarithm of one plus the number of jobs the operator had previously completed with the same method. t-values based on heteroskedasticity-robust (HC3) standard errors are in parentheses. \textsuperscript{*}, \textsuperscript{**}, and \textsuperscript{***} denote significance at the 10\%, 5\%, and 1\% levels.
\end{table}

\section{Economic analysis}

The results so far leave a manufacturer with a trade-off: IL frees the operator but occupies the cell for longer. Whether the exchange is worthwhile depends on what an hour of each is worth. We therefore put a price on operator time, compute and cell time, and derive the conditions under which IL costs less than CP. We then ask how the comparison changes when a plant adapts its programs faster than our operators did, and when compute becomes cheaper or faster.

\subsection{The value of operator time and cell time}

We find that the terms on which IL exchanged operator time for cell time differed sharply between the two sequences. In the position-varying sequence, operators saved 159 minutes at the cost of 230 additional minutes of cell time, whereas in the part-varying sequence they saved 247 minutes at the cost of only 14. To value the exchange, we distinguish the part of the training time during which an operator has to wait from the part that is available for other work.

For a given set of jobs, the variable cost of reconfiguration is

\begin{equation}
C = w (H + \alpha G) + g G + d T
\end{equation}

\noindent where \textit{w} is the hourly labour cost, \textit{g} is the hourly price of compute, \textit{d} is the value of the production forgone per hour for which the cell is occupied, and all times are in hours. The operator has to remain at the cell for a share \ensuremath{\alpha} of the training time, which we call attendance. We charge labour for that share and assume that the rest can be put to productive use. Under CP, \textit{G} = 0 and \textit{T} = \textit{H}. Equipment that is bought once, such as cameras and a leader arm, is a fixed cost and lies outside the comparison.

For the labour cost we use KRW 25,839 per hour, the average hourly wage of all employees in June 2025 (Ministry of Employment and Labor 2026), and for compute we use KRW 1,000 per GPU hour, based on rental prices for the DGX Spark (Table~5). In the experiment, operators waited throughout training, so full attendance is the observed condition. In a factory, however, operators may do other work during training, and production may be waiting for the cell. We evaluate lower attendance and a positive value of cell time as scenarios with the measured times.

\begin{table}[!htbp]
\caption{Reconfiguration time and relative cost by sequence and evaluation period.}
\label{tab5}
\fontsize{8}{9}\selectfont\setlength{\tabcolsep}{2.5pt}\noindent
\begin{tabular*}{\textwidth}{@{\extracolsep{\fill}}>{\raggedright\arraybackslash}p{5cm}cccc@{}}\toprule
Item & \shortstack{CP,\\position-varying} & \shortstack{IL,\\position-varying} & \shortstack{CP,\\part-varying} & \shortstack{IL,\\part-varying} \\ \midrule
\multicolumn{5}{@{}l}{\textit{Panel~A. Reconfiguration time (h)}} \\
Operator time & 5.00 & 2.34 & 5.71 & 1.59 \\
GPU time & 0.00 & 6.48 & 0.00 & 4.36 \\
Changeover time & 5.00 & 8.83 & 5.71 & 5.95 \\
\noalign{\vskip4pt}\multicolumn{5}{@{}l}{\textit{Panel~B. Relative cost (CP = 100)}} \\
Labour cost & 100 & 47 & 100 & 28 \\
Compute cost & 0 & 5 & 0 & 3 \\
Total cost, training unattended & 100 & 52 & 100 & 31 \\
\multicolumn{5}{@{}l}{Total cost, operator attends half of training} \\
\hspace*{1em}Jobs 1--9 & 100 & 165 & 100 & 87 \\
\hspace*{1em}Jobs 10--27 & 100 & 88 & 100 & 50 \\
\hspace*{1em}Jobs 1--27 & 100 & 117 & 100 & 69 \\
\multicolumn{5}{@{}l}{Total cost, operator waits throughout training} \\
\hspace*{1em}Jobs 1--9 & 100 & 265 & 100 & 143 \\
\hspace*{1em}Jobs 10--27 & 100 & 132 & 100 & 70 \\
\hspace*{1em}Jobs 1--27 & 100 & 182 & 100 & 107 \\
\noalign{\vskip4pt}\multicolumn{5}{@{}l}{\textit{Panel C. Break-even conditions}} \\
Share of GPU time the operator can attend & -- & 37\% & -- & 91\% \\
Compute-to-labour price ratio & -- & 0.41 & -- & 0.95 \\
Value of cell time relative to the hourly labour cost & -- & 0.63 & -- & 16.7 \\
\bottomrule\end{tabular*}

\vskip5pt\noindent\fontsize{8}{9}\selectfont\textit{Note}: Cost is operator time multiplied by the hourly labour cost plus GPU time multiplied by the hourly compute price, expressed relative to conventional programming over the same jobs in the same sequence. Where the operator attends training, the attended share of GPU time is also charged at the hourly labour cost. The hourly labour cost is KRW 25,839 and the hourly compute price KRW 1,000, a ratio of 0.04. The compute price is a rounded value based on rental prices of USD 0.75 to 0.79 per hour for the DGX Spark, equal to KRW 991 to 1,044 at KRW 1,321.2 per USD on 10 December 2026. Unless jobs are specified, entries cover all 27 jobs. The break-even conditions in Panel C are those at which the two methods cost the same over all 27 jobs. The break-even value of cell time applies to unattended training, with changeover time charged at that value. Both reversals in the cost ranking between jobs~10--27 and the full sequence, at half attendance in the position-varying sequence and at full attendance in the part-varying sequence, persisted when each matched pair was excluded in turn. Changeover time may differ from the sum of operator time and GPU time because of rounding.
\end{table}

We find that IL costs less than CP when operators do other work during training. We begin with the case most favourable to IL, in which training is unattended and no production is forgone. Table~5 shows that IL then cost 52\% of CP in the position-varying sequence and 31\% in the part-varying sequence. IL cost less from the first job in both sequences, and only one of the 54 comparisons, job~9 of the position-varying sequence, favoured CP. Figure~9 shows that the cost ratio fell from one phase to the next in the position-varying sequence and remained close to 30\% throughout the part-varying sequence.

\begin{figure}[!htbp]
\centering
\includegraphics[width=0.635\textwidth]{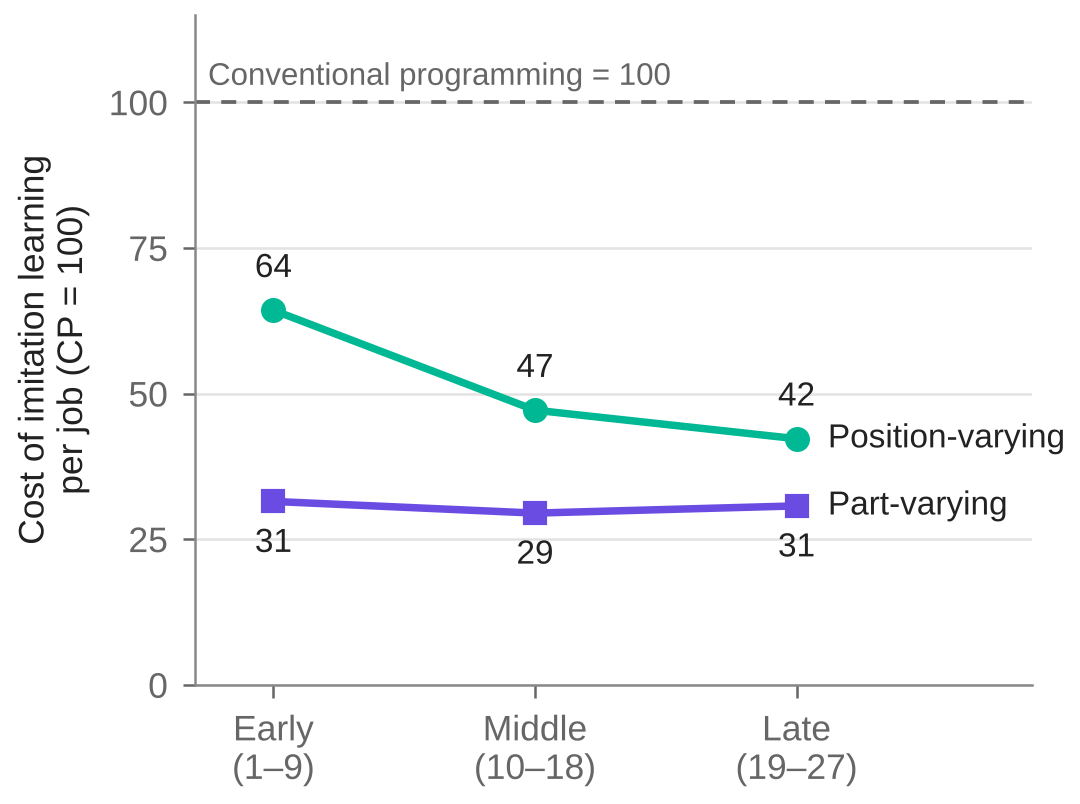}
\caption{Variable cost per job with unattended training and no charge for cell time. Conventional programming equals 100 in each phase and sequence.}
\label{fig9}
\end{figure}

However, the ranking reverses when operators are idle during training and their waiting time is charged as labour. Table~5 shows that, under the observed condition of full attendance, and again with no production forgone, IL cost 82\% more than CP over all 27 jobs of the position-varying sequence and 7\% more over those of the part-varying sequence. In the part-varying sequence, moreover, the comparison depended on the period evaluated. IL cost 43\% more than CP over the first nine jobs but 30\% less over the last 18, and these later savings recovered only about two thirds of the initial difference. A manufacturer that considers only recent changeovers would reach a different conclusion from one that counts the whole sequence.

The period evaluated also matters when operators attend only half of the training. In the position-varying sequence, IL cost 65\% more over the first nine jobs and 12\% less over the last 18. Because the later savings recovered less than a third of the initial difference, the full sequence cost 17\% more. In the part-varying sequence, by contrast, IL cost less in both periods and 31\% less overall.

These cases raise the question of how much attendance is possible before CP becomes the cheaper method. With no charge for cell time, IL cost less over all 27 jobs as long as attendance did not exceed 37\% in the position-varying sequence and 91\% in the part-varying sequence. In other words, operators had to do other work for at least 63\% and 9\% of the training time, respectively. Over the last 18 jobs alone, the attendance limit rose from 37\% to 63\% in the position-varying sequence, and in the part-varying sequence IL cost less at any level of attendance. The ranking of the two methods depended on the period evaluated whenever attendance lay between 37\% and 63\% in the position-varying sequence, or above 91\% in the part-varying sequence.

The attendance limits above assume that the cell has time to spare. When production is waiting for the cell, a positive value of cell time lowers the limits (Figure~10). With unattended training, the two methods cost the same when an hour of cell time was worth 0.63 times the hourly labour cost in the position-varying sequence and about 17 times that cost in the part-varying sequence, where IL added only 14 minutes of changeover time. At half attendance, CP cost less in the position-varying sequence even when cell time was free, whereas in the part-varying sequence the break-even value of an hour of cell time was 7.5 times the hourly labour cost. IL therefore pays where the cell can afford to wait or where, as in the part-varying sequence, IL adds little changeover time.

\begin{figure}[!htbp]
\centering
\includegraphics[width=0.784\textwidth]{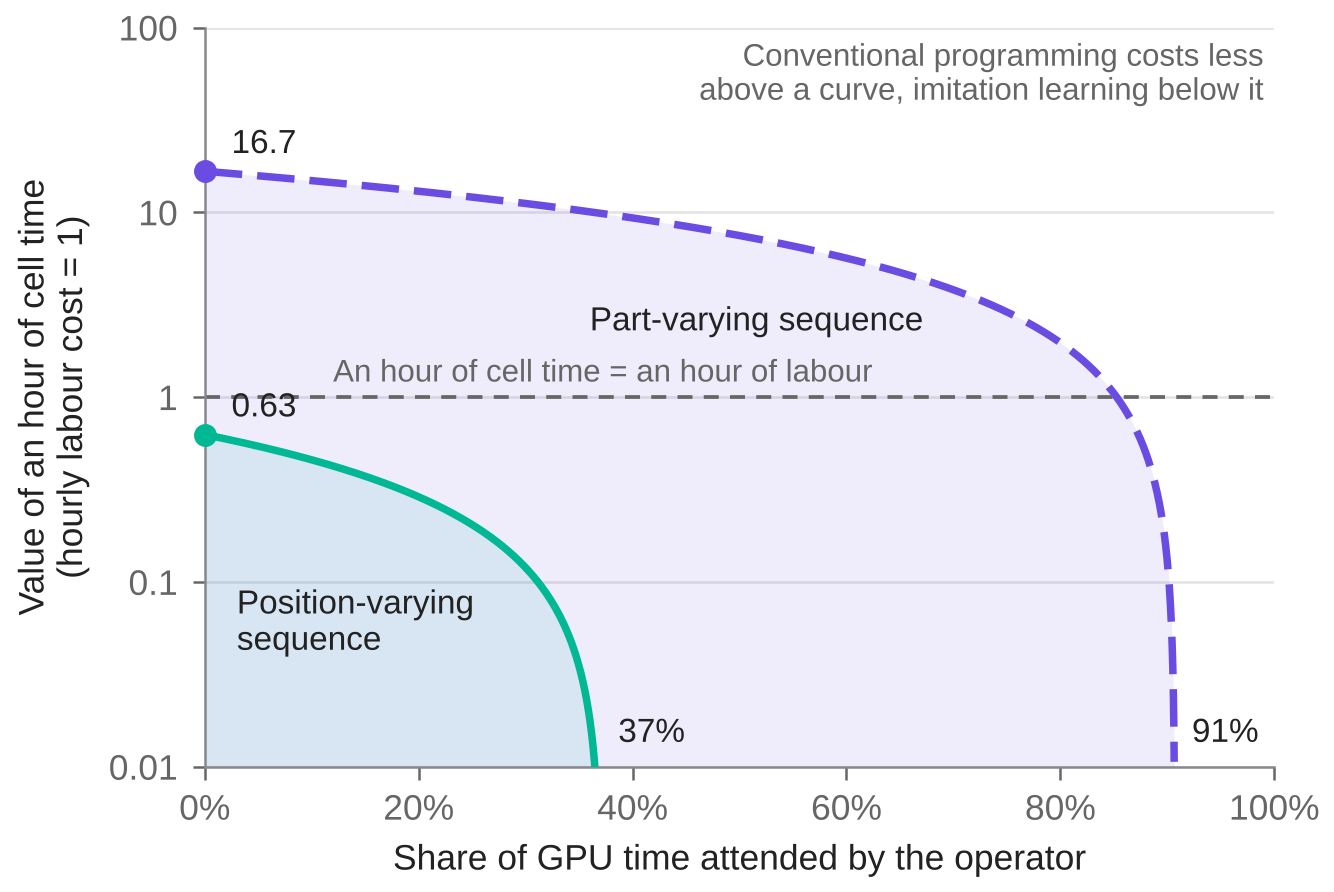}
\caption{Break-even value of an hour of cell time relative to the hourly labour cost, by operator attendance. Imitation learning costs less below each curve. The vertical scale is logarithmic. At zero cell cost the break-even attendance shares are 37\% and 91\%. The part-varying curve starts at 16.7 because imitation learning added only 14 minutes of changeover time in that sequence.}
\label{fig10}
\end{figure}

The delay is not inevitable, however. Training need not interrupt production, because a plant can train a policy on a separate cell or while the preceding job is still running. If all GPU training takes place in parallel with production and the other activities remain unchanged, the production cell is occupied only during the operator's active work under either method. Because IL required 63\% less operator time, a higher value of cell time then favours IL. We calculate that, even with operators waiting throughout training, IL would have cost less over all 27 jobs once an hour of cell time was worth more than 1.5 times the hourly labour cost in the position-varying sequence and 0.10 times in the part-varying sequence. Where this arrangement requires a second cell, the cost of that cell has to be set against the production it keeps running. The comparisons with no charge for cell time are unaffected. Preparing conventional programs offline would likewise reduce their use of the production cell.

\subsection{Break-even adaptation time of conventional programs}

The conditions above rest on the time that CP took in our experiment. Manufacturers differ, however, in the time they need to adapt an existing program, and that time can be measured or estimated from the programs themselves (Mabkhot et al. 2026). For a plant considering IL, the relevant benchmark is therefore its own adaptation time, and we derive the value at which the two methods cost the same (Table~6). For unattended training, this break-even time per job is the cost of IL per job divided by \textit{w} + \textit{d}, and a plant that adapts its programs faster spends less with CP.

\begin{table}[!htbp]
\caption{Time per job at which conventional programming costs the same as imitation learning (min).}
\label{tab6}
\fontsize{8}{9}\selectfont\setlength{\tabcolsep}{2.5pt}\noindent
\begin{tabular*}{\textwidth}{@{\extracolsep{\fill}}>{\raggedright\arraybackslash}p{5cm}cc@{}}\toprule
Value of an hour of cell time (hourly labour cost = 1) & \shortstack{Position-varying} & \shortstack{Part-varying} \\ \midrule
0 & 5.76 & 3.90 \\
0.5 & 10.38 & 7.01 \\
1 & 12.69 & 8.56 \\
2 & 15.00 & 10.11 \\
5 & 17.31 & 11.67 \\
10 & 18.36 & 12.37 \\
Observed time of conventional programming & 11.10 & 12.69 \\
Observed time, preparation and trials only & 5.14 & 5.15 \\
\bottomrule\end{tabular*}

\vskip5pt\noindent\fontsize{8}{9}\selectfont\textit{Note}: Training is unattended. Each entry in the first six rows is the operator time per job of conventional programming at which Equation~(2) gives the same cost for the two methods, given the measured operator time and GPU time of imitation learning.
\end{table}

We find that CP was fast enough to compete with IL in one sequence but not in the other. Table~6 shows that, when an hour of cell time was worth an hour of labour, CP broke even at 12.69 minutes per job in the position-varying sequence and at 8.56 minutes in the part-varying sequence. The observed means were 11.10 and 12.69 minutes, respectively. The same valuation of labour and cell time therefore favoured CP in the first sequence and IL in the second. In the part-varying sequence, CP would have matched the cost of IL if reconfiguration time under CP had fallen by about one third, from 12.69 to 8.56 minutes per job. Holding preparation and trial times constant, such a fall would require a reduction of about 55\% in the time spent teaching, editing and modifying the program.

CP has to be faster still when cell time is free. With no charge for cell time, the break-even times fell to 5.76 and 3.90 minutes. Preparation and trials alone took 5.14 and 5.15 minutes under CP. Our estimates imply that, even if all teaching and editing were eliminated, CP would still remain above the break-even time in the part-varying sequence.

\subsection{Compute price and training speed}

The comparison depends not only on the time that CP takes but also on the compute that IL uses. We find that the price of compute has little effect on cost, whereas the speed of compute has a large effect on the delay. A lower rental price reduces the charge for a training run of a given duration (Figure~11a). With unattended training and no charge for cell time, labour alone amounted to 47\% and 28\% of the cost of CP in the two sequences, and these shares are the lower bounds that relative cost approaches as compute becomes cheaper. Conversely, we calculate that compute would have to be about 10.6 and 24.4 times as expensive as it was in the experiment to eliminate the cost advantage of IL. At the historical rate at which operations per dollar have doubled, about every 2.5 years (Hobbhahn and Besiroglu 2022), compute was that expensive in about 2017 and 2014.

Faster compute, in contrast, shortens the time for which the cell is out of production (Figure~11b). If we hold operator time and the training workload fixed and assume that training time is inversely proportional to compute performance, the two methods take the same cumulative time at 2.4 times the performance used in the experiment in the position-varying sequence and at 1.1 times in the part-varying sequence. Faster compute would reduce the main drawback of IL, which is the delay rather than the price of training. Taken together, the results in this section show that IL pays where operators can do other work during training and the cell can afford to wait, and that faster training would relax both conditions.

\begin{figure}[!htbp]
\centering
\includegraphics[width=1.000\textwidth]{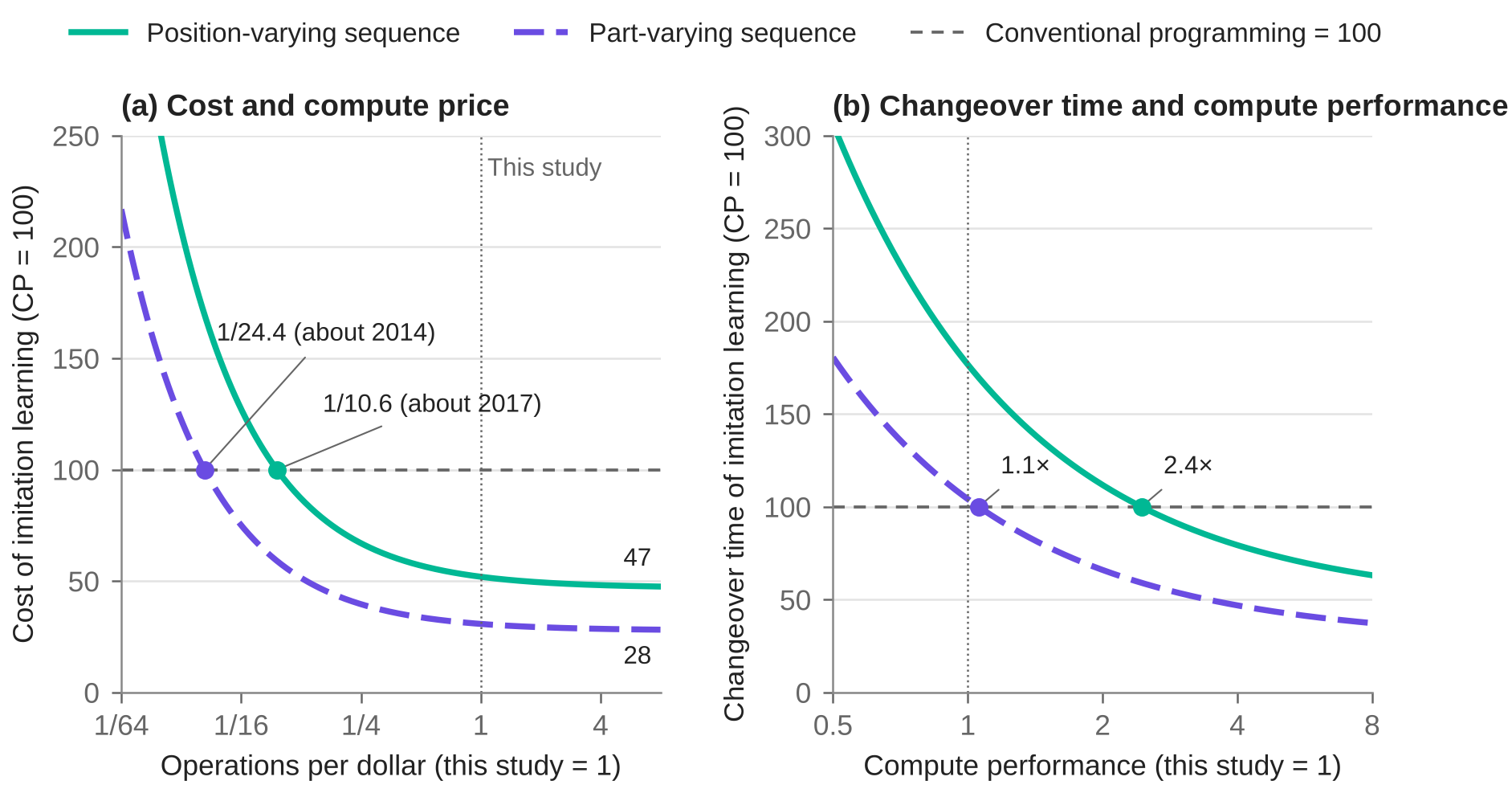}
\caption{(a) Relative variable cost as operations per dollar change at fixed training duration. (b) Relative changeover time as compute performance changes at fixed workload. Both horizontal axes use logarithmic scales normalised to the experimental setting. Dots mark parity with conventional programming. The years in panel (a) assume that operations per dollar double every 2.5 years, with 2026 as the base.}
\label{fig11}
\end{figure}

\section{Discussion}

Our experiment shows that IL saved operator time on almost every changeover, but that whether IL also saved money depended on what operators did during training and on the period over which the two methods were compared. These results have implications for research on changeovers, for research on robot learning, and for manufacturers.

For research on changeovers, our results imply that a cost model for a learned policy needs to carry operator time and cell time as separate inputs. Barravecchia, Mastrogiacomo, and Franceschini (2023) show how setup time and lot size enter the economic evaluation of robotic assembly, with reprogramming as one component of setup. A single setup time suits the lead-through programming we observed, because the operator and the cell are occupied for the same time. Under IL, by contrast, training continues after the operator has demonstrated the task, while the cell may remain unavailable. Staffing assignments and the production schedule provide evidence on the value of each resource, and the expected number of changeovers determines how many opportunities the plant will have to recover its early expenditure on training.

A plant that already uses IL and a plant that is considering IL can draw opposite conclusions from the same results, because early expenditure has to be recovered on later jobs. A plant that already uses a learned policy may reasonably look to its recent changeovers when it estimates the cost of the next job. A plant that is considering adoption, however, also needs to know what it will cost to reach that level of performance. In our experiment the two views led to different choices. With operators waiting throughout training, the last 18 jobs of the part-varying sequence favoured IL, whereas the full sequence favoured CP. Villagrossi et al. (2023) suggest that daily use can recover the time operators invest in learning a new interface. We measure such a recovery when it is the robot that has to learn, and the savings on the last 18 jobs recovered about two thirds of the additional cost of the first nine.

How much a plant recovers also differed with the order in which jobs arrived. The two sequences covered exactly the same configurations, and yet each minute of operator time saved cost about 1.4 additional minutes of cell time in the position-varying sequence and only 0.06 minutes in the part-varying sequence. Across the two sequences, IL added 244 minutes of changeover time, all of which had accumulated by job~9 of each sequence. Over the remaining 18 jobs, the position-varying sequence lost a further 54 minutes, whereas the part-varying sequence recovered about the same amount. The first encounters with the second and third parts, on jobs~10 and 19, accounted for 30 of those 54 minutes. Research on generalisation shows how task variation affects success rates (Lin et al. 2025; Xie et al. 2023). Our results indicate that, for production scheduling, the timing of that variation matters as well. A count of product variants alone would not capture the difference, because both sequences contain the same variants.

For research on robot learning, our results show that the distinction between human time and clock time (Johns 2022) takes on an economic meaning on the shop floor. During training, the operator had no further teaching to do, yet the cell could not produce. A plant that records only when a cell is ready again would have missed a saving in operator time in half of our matched comparisons. Estimates of the time needed to learn individual tasks (Chen et al. 2026; Hausdörfer et al. 2026; Muppidi et al. 2026) tell a manufacturer how quickly a robot can acquire a skill. Our evaluation over a sequence of changeovers adds how much of the initial cost a given production programme allows the manufacturer to recover.

For manufacturers, our results suggest three questions to ask before investing in IL. The first question is how much time operators currently spend adapting and testing a program, because the size of the labour saving depends on the conventional alternative. Studies of programming interfaces show that the time required to teach a robot varies substantially with the tools available to the operator (Stenmark, Haage, and Topp 2017; Villagrossi et al. 2023). In our comparison, operators could reuse previously taught waypoints, and even when every waypoint was available, assembling and testing the program took longer than the operator's work under IL. Plants that use other programming tools can assess from Table~6 whether their own adaptation times would change this ranking.

The second question is how much of the training time operators could devote to other work. At the prices studied, CP was cheaper in both sequences when operators waited throughout training, even if the cell had spare capacity. IL became the cheaper method once operators could use more than 63\% of the training time elsewhere in the position-varying sequence, and more than 9\% in the part-varying sequence. The third question is whether the cell can afford to wait. A plant with orders waiting must also account for the production lost while the cell is stopped, although training on a separate cell or during the preceding job can reduce that loss. Together with the anticipated sequence of jobs, the answers allow the plant to judge whether the labour saved is sufficient to cover the cost of training and the delay in returning the cell to production.

\section{Conclusions}

In this paper, we compared IL with CP on operator time, changeover time and cost over two sequences of the same 27 pick-and-place configurations. On time, we find that IL saves labour but delays production. IL reduced mean operator time by 63\% and increased mean changeover time by 38\%. The labour saving was present from the first job and persisted even when CP required no new waypoints. The delay, by contrast, arose from training the policy between demonstration and testing, and shrank as jobs accumulated.

On cost, we find that whether the labour saving is worth the delay depends on two factors. The first factor is what operators do during training. With no charge for cell time, IL cost 48\% less than CP in the position-varying sequence and 69\% less in the part-varying sequence when operators did other work throughout training, but 82\% and 7\% more when operators were idle. The second factor is the period evaluated. Even when operators were idle, IL cost 30\% less than CP over the last 18 jobs of the part-varying sequence, but 7\% more over all 27. Gains on individual jobs therefore do not necessarily add up to a saving over a full sequence, and a manufacturer that estimated the cost of adoption from recent changeovers alone would have reached a different decision.

Taken together, these results show that IL pays where operators can do other work during training and the cell can afford to wait. With no charge for cell time, IL cost less than CP once operators could use more than 63\% of the training time for other work in the position-varying sequence, and more than 9\% in the part-varying sequence. Faster learning would shorten the delay, but a plant that can redeploy its operators, or train policies away from the production cell, can benefit from IL without waiting for such progress. More broadly, the case for IL rests not only on how quickly a robot learns but also on what the operator and the cell can do while the robot is learning.

Our study has limitations that future work can address. We studied ACT and waypoint-based programming on one cell, and each method completed each sequence once. The four operators were authors of this paper, and their times may differ from those of production staff. Under ACT, the part-varying sequence was run second, and operators adjusted the number of demonstrations and the amount of training as they gained experience. The observations therefore do not isolate an effect of job order. Moreover, our comparison ends at three consecutive successful trials. Future work should repeat the comparison with production staff and should follow both methods beyond acceptance and into production, to compare their reliability and cycle time.

\section*{Data availability statement}

The data that support the findings of this study are available from the corresponding author, H. J. Na, upon reasonable request.

\section*{Disclosure statement}

The authors report there are no competing interests to declare.

\section*{Funding}

This work received no funding.

\section*{Author contributions}

All authors contributed equally to conceptualization, methodology, investigation, formal analysis, visualization, writing of the original draft, and review and editing.

\section*{Ethics statement}

Ethical approval was not required, as the operators in the experiment were authors of this paper.

\section*{References}
\begin{list}{}{\fontsize{10}{12}\selectfont\leftmargin=1.5em\itemindent=-1.5em\labelwidth=0pt\labelsep=0pt\listparindent=0pt\itemsep=0pt\parsep=0pt\topsep=0pt}

\item Antonelli, D., S. Astanin, and G. Bruno. 2016. ``Applicability of Human-Robot Collaboration to Small Batch Production.'' In \textit{Collaboration in a Hyperconnected World}, IFIP Advances in Information and Communication Technology 480, 24--32. Cham: Springer. \url{https://doi.org/10.1007/978-3-319-45390-3_3}

\item Babcinschi, M., F. Cruz, N. Duarte, S. Santos, S. Alves, and P. Neto. 2025. ``Offline Robot Programming Assisted by Task Demonstration: An AutomationML Interoperable Solution for Glass Adhesive Application and Welding.'' \textit{International Journal of Computer Integrated Manufacturing} 38 (7): 864--875. \url{https://doi.org/10.1080/0951192X.2024.2358042}

\item Barekatain, A., H. Habibi, and H. Voos. 2024. ``A Practical Roadmap to Learning from Demonstration for Robotic Manipulators in Manufacturing.'' \href{https://arxiv.org/abs/2406.07678}{arXiv:2406.07678}

\item Barravecchia, F., L. Mastrogiacomo, and F. Franceschini. 2023. ``A General Cost Model to Assess the Implementation of Collaborative Robots in Assembly Processes.'' \textit{The International Journal of Advanced Manufacturing Technology} 125 (11--12): 5247--5266. \url{https://doi.org/10.1007/s00170-023-10942-z}

\item Chen, G., M. Wang, T. Cui, Z. Zhou, Q. Shao, X. Li, H. Su, et al. 2026. ``HOST: Robots Acquire Manipulation Skills in Seconds from a Single Human Video.'' \href{https://arxiv.org/abs/2607.20033}{arXiv:2607.20033}

\item Dall'Alba, D., and F. Boriero. 2025. ``Towards an Intuitive Industrial Teaching Interface for Collaborative Robots: Gamepad Teleoperation vs. Kinesthetic Teaching.'' \textit{The International Journal of Advanced Manufacturing Technology} 138 (3--4): 1505--1522. \url{https://doi.org/10.1007/s00170-025-15657-x}

\item Dimosthenopoulos, D., F. P. Basamakis, C. Glykos, A. C. Bavelos, G. Mountzouridis, and S. Makris. 2025. ``A Digital Twin-Based Paradigm for Programming and Control of Cooperating Robots in Reconfigurable Production Systems.'' \textit{International Journal of Computer Integrated Manufacturing} 38 (10): 1443--1463. \url{https://doi.org/10.1080/0951192X.2024.2428683}

\item Düzgün, E. 2026. ``Learning from Demonstration for Robotic Deburring and Polishing: A Systematic Mapping Study.'' \textit{Journal of Manufacturing and Materials Processing} 10 (8): 293. \url{https://doi.org/10.3390/jmmp10080293}

\item Egelman, C. D., D. Epple, L. Argote, and E. R. H. Fuchs. 2017. ``Learning by Doing in Multiproduct Manufacturing: Variety, Customizations, and Overlapping Product Generations.'' \textit{Management Science} 63 (2): 405--423. \url{https://doi.org/10.1287/mnsc.2015.2352}

\item Ettlie, J. E., and J. D. Penner-Hahn. 1994. ``Flexibility Ratios and Manufacturing Strategy.'' \textit{Management Science} 40 (11): 1444--1454. \url{https://doi.org/10.1287/mnsc.40.11.1444}

\item Hausdörfer, O., L. Schwarz, G. Marko, C. Dietz, T. Class, L. Hofer, J. Y.-J. Li, J. Hechtl, R. Römer, and A. P. Schoellig. 2026. ``Learning Where It Matters: Autonomous Data Collection and Offline Reinforcement Learning for Local Contact-Rich Manipulation.'' \href{https://arxiv.org/abs/2607.15982}{arXiv:2607.15982}

\item He, H., J. Laufer, Z. Zheng, D. Elkan-gonzalez, R. Goyal, X. Li, S. Lu, et al. 2026. ``Industrial Dexterity Benchmark: A Hardware--Software Benchmarking Platform for Industrial Dexterous Manipulation.'' \href{https://arxiv.org/abs/2607.14021}{arXiv:2607.14021}

\item Herzog, A., K. Rao, K. Hausman, Y. Lu, P. Wohlhart, M. Yan, J. Lin, et al. 2023. ``Deep RL at Scale: Sorting Waste in Office Buildings with a Fleet of Mobile Manipulators.'' In \textit{Robotics: Science and Systems XIX}. \url{https://doi.org/10.15607/RSS.2023.XIX.022}

\item Hobbhahn, M., and T. Besiroglu. 2022. ``Trends in GPU Price-Performance.'' Epoch AI. \url{https://epoch.ai/publications/trends-in-gpu-price-performance}

\item Johns, E. 2022. ``Back to Reality for Imitation Learning.'' In \href{https://proceedings.mlr.press/v164/johns22a/johns22a.pdf}{\textit{Proceedings of the 5th Conference on Robot Learning (CoRL 2021)}}, PMLR 164.

\item Kim, Y., V. Q. Nguyen, T. Kim, Y. J. Heo, and J. Lee. 2026. ``Learning-Augmented Robotic Automation for Real-World Manufacturing.'' \textit{Nature Communications}. Advance online publication. \url{https://doi.org/10.1038/s41467-026-79488-4}

\item Koren, Y., U. Heisel, F. Jovane, T. Moriwaki, G. Pritschow, G. Ulsoy, and H. Van Brussel. 1999. ``Reconfigurable Manufacturing Systems.'' \textit{CIRP Annals} 48 (2): 527--540. \url{https://doi.org/10.1016/S0007-8506(07)63232-6}

\item KPMG. 2026. ``Physical AI: 96 Per Cent of the Companies Surveyed Have Strategically Embedded the Technology, Yet Only 6 Per Cent Have Defined Measurable Targets.'' Press release, December 16. \url{https://kpmg.com/de/en/media/press-releases/2026/12/physical-ai-96-per-cent-of-the-companies-surveyed-have-strategically-embedded-the-technology-yet-only-6-per-cent-have-defined-measurable-targets.html}

\item Li, Y., and Z. Wu. 2026. ``AM-ARM200: An Open-Source 6+1 DoF Robot Arm.'' GitHub repository. Accessed December 19, 2026. \url{https://github.com/liyiteng/AM-ARM}

\item Lin, F., Y. Hu, P. Sheng, C. Wen, J. You, and Y. Gao. 2025. ``Data Scaling Laws in Imitation Learning for Robotic Manipulation.'' In \textit{International Conference on Learning Representations (ICLR 2025)}. \href{https://arxiv.org/abs/2410.18647}{arXiv:2410.18647}

\item Löfving, M., P. Almström, C. Jarebrant, B. Wadman, and M. Widfeldt. 2018. ``Evaluation of Flexible Automation for Small Batch Production.'' \textit{Procedia Manufacturing} 25: 177--184. \url{https://doi.org/10.1016/j.promfg.2018.06.072}

\item Mabkhot, M. M., H. S. Fadhlillah, R. Rabiser, A. Zoitl, N. Lohse, and P. Ferreira. 2026. ``Complexity Index-Based Graph Network Estimation for Adapting Control Programs in Cyber-Physical Production Systems.'' \textit{International Journal of Computer Integrated Manufacturing}. Advance online publication. \url{https://doi.org/10.1080/0951192X.2026.2657827}

\item Mandlekar, A., C. Garrett, D. Xu, and D. Fox. 2023. ``Human-in-the-Loop Task and Motion Planning for Imitation Learning.'' In \textit{Proceedings of the 7th Conference on Robot Learning (CoRL 2023)}, PMLR 229. \href{https://arxiv.org/abs/2310.16014}{arXiv:2310.16014}

\item McIntosh, R. I., S. J. Culley, A. R. Mileham, and G. W. Owen. 2000. ``A Critical Evaluation of Shingo's `SMED' (Single Minute Exchange of Die) Methodology.'' \textit{International Journal of Production Research} 38 (11): 2377--2395. \url{https://doi.org/10.1080/00207540050031823}

\item Ministry of Employment and Labor. 2026. \textit{Survey on Labor Conditions by Employment Type, June 2025}. Sejong: Ministry of Employment and Labor.

\item Mouret, J.-B. 2026. ``Succeeding 200 Times Is Not Succeeding 20 Times.'' Technical report, Bleu Robotics, November 13. \url{https://bleu-robotics.com/blog/novares-packing-1-hour-trial}

\item Muppidi, A., L. Ankile, J. H. Yao, A. Sridhar, B. Kim, and C. Finn. 2026. ``Live Imitation: Robot Learning in Minutes.'' \href{https://arxiv.org/abs/2612.16126}{arXiv:2612.16126}

\item Novares. 2026. ``PoC Conducted at Novares' Seseña Plant Delivers First Results.'' Press release, November 17. \url{https://www.novaresteam.com/poc-conducted-at-novares-sesena-plant-delivers-first-results/}

\item Ravichandar, H., A. S. Polydoros, S. Chernova, and A. Billard. 2020. ``Recent Advances in Robot Learning from Demonstration.'' \textit{Annual Review of Control, Robotics, and Autonomous Systems} 3: 297--330. \url{https://doi.org/10.1146/annurev-control-100819-063206}

\item Riley, S. 2026. ``With Imitation Learning, AI Makes the Move Into the Machine.'' \textit{OEM Magazine}, April 20. \url{https://www.oemmagazine.org/engineering/machine-design/article/22964882/imitation-learning-how-ai-is-moving-into-machines}

\item Sarivan, I.-M., O. Madsen, and B. V. Wæhrens. 2024. ``Automatic Welding-Robot Programming Based on Product-Process-Resource Models.'' \textit{The International Journal of Advanced Manufacturing Technology} 132 (3--4): 1931--1950. \url{https://doi.org/10.1007/s00170-024-13409-x}

\item Stenmark, M., M. Haage, and E. A. Topp. 2017. ``Simplified Programming of Re-usable Skills on a Safe Industrial Robot: Prototype and Evaluation.'' In \textit{Proceedings of the 2017 ACM/IEEE International Conference on Human-Robot Interaction}, 463--472. New York: ACM. \url{https://doi.org/10.1145/2909824.3020227}

\item Villagrossi, E., M. Delledonne, M. Faroni, M. Beschi, and N. Pedrocchi. 2023. ``Hiding Task-Oriented Programming Complexity: An Industrial Case Study.'' \textit{International Journal of Computer Integrated Manufacturing} 36 (11): 1629--1648. \url{https://doi.org/10.1080/0951192X.2023.2203676}

\item Wan, W., Y. Zhu, R. Shah, and Y. Zhu. 2023. ``LOTUS: Continual Imitation Learning for Robot Manipulation Through Unsupervised Skill Discovery.'' \href{https://arxiv.org/abs/2311.02058}{arXiv:2311.02058}

\item Wang, W., Z. Li, Y. Lei, D. Martinez, X. Gao, Y. Jiang, C. Jiang, Y. Wu, D. Terzopoulos, and R. Gong. 2026. ``SUN: Agentic Robot Policy Learning with Persistent Task Programs.'' \href{https://arxiv.org/abs/2608.31167}{arXiv:2608.31167}

\item Xie, A., L. Lee, T. Xiao, and C. Finn. 2023. ``Decomposing the Generalization Gap in Imitation Learning for Visual Robotic Manipulation.'' \href{https://arxiv.org/abs/2307.03659}{arXiv:2307.03659}

\item Zhao, T. Z., V. Kumar, S. Levine, and C. Finn. 2023. ``Learning Fine-Grained Bimanual Manipulation with Low-Cost Hardware.'' In \textit{Robotics: Science and Systems (RSS 2023)}. \href{https://arxiv.org/abs/2304.13705}{arXiv:2304.13705}

\end{list}

\section*{Appendix~A. Equipment and implementation}

The AM-ARM200 used Feetech STS3095 and STS3215 serial bus servos at 12 V and a USB serial connection to a PC. The arm was mounted midway along one side of an LED-lit 810 \ensuremath{\times} 700 mm frame. Two Innomaker U20CAM-720P cameras recorded at 30 frames per second with a maximum resolution of 1280 \ensuremath{\times} 720 pixels. Camera views, approach direction and grasp pose were held constant.

Both S45C steel pins were 50 mm long. The cylinder was 16 mm in diameter and the rectangular pin had a 12 \ensuremath{\times} 8 mm cross-section. The 20-tooth plastic gear was 22 mm in diameter. A 60 mm cube held each part in a fitted recess. The receiving box had the same external dimensions. Pick and place positions formed parallel rows 240 mm apart, with centres 70 mm apart along each row. Positions were numbered in the same direction and lay within 460 mm of the base.

The conventional controller ran a Python 3.12 command-line module on Ubuntu 22.04 over the LeRobot 0.6.1 motor driver. Each file specified a home pose, retreat pose, gripper opening, part-specific closing value, three pick waypoints (approach, grasp and lift) and three place waypoints (transfer, approach and release). In the first position-varying job, operators spent 18.2 of 29.5 minutes teaching and modifying the program. The next change of place position took 11.8 minutes, including 7.3 minutes of teaching.

ACT used LeRobot 0.7.0, a chunk size of 100, 100 executed steps per chunk, no temporal ensembling, a batch size of 8 and a learning rate of 1 \ensuremath{\times} 10\textsuperscript{\ensuremath{-}5}. The number of optimisation steps depended on the number of epochs, total demonstration duration, frame rate and batch size.

\section*{Appendix~B. Estimates excluding the initial jobs}

Excluding the first job in each run, the log specification in Table~3, column~3 gave coefficients of 1.50 (\textit{t} = 6.71) on IL and \ensuremath{-}0.57 (\textit{t} = \ensuremath{-}6.25) on its interaction with log order for changeover time. The corresponding estimates for operator time were \ensuremath{-}0.60 (\textit{t} = \ensuremath{-}3.25) and \ensuremath{-}0.15 (\textit{t} = \ensuremath{-}2.01). In the sequence comparison, the interaction between IL and the part-varying indicator was \ensuremath{-}0.47 (\textit{t} = \ensuremath{-}2.59) for log changeover time and \ensuremath{-}0.39 (\textit{t} = \ensuremath{-}2.52) for log operator time.

\end{document}